\documentclass[final,3p,times,authoryear,nopreprintline]{elsarticle}
\usepackage{lmodern}

\usepackage{amsmath,amsfonts,amssymb}
\newsavebox{\trcbox}
\newcommand{\trcfit}[1]{\sbox{\trcbox}{#1}%
  \ifdim\wd\trcbox>\linewidth\resizebox{\linewidth}{!}{\usebox{\trcbox}}%
  \else\usebox{\trcbox}\fi}
\usepackage{array,textcomp,url,verbatim,graphicx,booktabs,float}
\usepackage{xcolor}
\usepackage{tikz}
\usetikzlibrary{positioning,arrows.meta,fit,backgrounds,shapes.geometric}
\ifdefined
\fi
\begin{document}
\begin{frontmatter}

\title{Benchmarking vision-language models for\\coding iRAP road attributes from street imagery}

\author[a]{Zhi Hern Tom\corref{cor1}}
\ead{zhihern.tom@student.unimelb.edu.au}
\author[b]{Seyed Sina Mohri}
\ead{smohri@swin.edu.au}
\author[a]{Neema Nassir}
\ead{neema.nassir@unimelb.edu.au}
\author[a]{Shanika Karunasekera}
\ead{karus@unimelb.edu.au}
\address[a]{Department of Infrastructure Engineering, Faculty of Engineering and Information Technology, University of Melbourne, Victoria, Australia}
\address[b]{Department of Management and Marketing, School of Business, Law and Entrepreneurship, Swinburne University of Technology, Victoria, Australia}
\cortext[cor1]{Corresponding author.}

\begin{abstract}
Proactive road safety assessments under the International Road Assessment Programme (iRAP) code infrastructure on every 100-m segment, but manual coding from street imagery is slow, costly and hard to scale. Severe class imbalance also lets automated coders score well on average while missing rare, hazardous configurations. We test whether locally fine-tuned open vision-language models (VLMs) automate prescribed iRAP coding more accurately and transfer better across regions than supervised vision models, and propose an imbalance-aware evaluation protocol centred on a baseline-adjusted skill score. We fine-tune three open VLMs (Qwen3.5~0.8B, Qwen3-VL~2B and Gemma~4~E2B) on single- and three-view Victorian street panoramas to predict 36 scored iRAP attributes from textual code definitions, benchmarking them against three supervised convolutional networks and a majority-class baseline on identical roads. On a held-out Victorian region, single-view fine-tuning raises VLM accuracy from 0.370 to 0.429 zero-shot to 0.843 to 0.847, above the 0.779 majority-class baseline. Under an expanded multi-view recipe, the two larger VLMs reach 0.876 to 0.881 accuracy, outperforming all matched convolutional baselines (0.857 to 0.870), with higher recall on common classes and the largest gains on speed limits and named road features. On an external Thai corridor coded under another programme, fine-tuned VLMs drop less in accuracy (0.24 to 0.26 versus 0.30 to 0.33 for matched single-view baselines) and reach 0.629 to 0.635 versus 0.566 to 0.601 under expanded training. These models show promise as human-verified pre-coders, weighed against rare-class omissions and inference time.
\end{abstract}


\end{frontmatter}

\section{Introduction}
\label{sec:intro}

Road safety assessment has traditionally relied on historical crash records to identify hazardous locations and prioritise engineering upgrades. Because crash data are sparse and record harm only after collisions occur, reactive approaches struggle to detect risk on unmonitored networks or newly modified corridors. In response, road authorities worldwide increasingly pair crash analysis with proactive infrastructure safety assessment, which evaluates the built-in protection a road offers to vehicle occupants, motorcyclists, cyclists and pedestrians before crashes accumulate. The International Road Assessment Programme (iRAP) is one of the most widely adopted global standards for this task, operating through national and regional programmes such as AusRAP in Australia and ThaiRAP in Thailand~\citep{irap}. Under the iRAP methodology, trained analysts inspect geo-referenced street-level imagery along nominally 100-m road segments and assign integer codes across a prescribed catalogue of road, roadside, intersection, speed and user-facility attributes~\citep{irap}. Combined with supplementary survey inputs such as traffic volumes and operating speeds, these structured records underpin standardised Star Ratings and investment plans aimed at reducing severe road trauma, a persistent public-health burden estimated at 1.19 million deaths globally in 2021, more than half among vulnerable road users~\citep{who2023}.

Despite the value of the iRAP standard, manual road coding remains a major bottleneck. Coding a single network requires specialised survey vehicles, trained and accredited personnel, repeated quality reviews and safeguards against visual fatigue~\citep{irap}. As a result, full-network coding is expensive, time-consuming and difficult to repeat regularly as roads change, leaving large portions of regional and low-resource road networks unassessed or outdated. Widely available street-level imagery offers a practical pathway toward repeatable, lower-cost assessment, and iRAP's Accelerated and Intelligent Capture (AiRAP) initiative reflects growing institutional interest in automated data provision~\citep{airap}. Yet generating a complete, standard-compliant iRAP record from images is much harder than detecting a few isolated objects. The coding manual defines 52 road attributes spanning seven thematic categories, from binary presence indicators and geometric distance bands to regulatory speed limits and multi-category feature types. Table~\ref{tab:irap_overview} summarises the full 52-attribute framework and identifies which attributes are available and targeted in this study.

\begin{table*}[!t]
\centering
\caption{Overview of the 52 visual road safety attributes in the iRAP Coding Manual~\citep{irap} and their scope in this study.}
\label{tab:irap_overview}
\footnotesize\setlength{\tabcolsep}{3.5pt}
\begin{tabular*}{\linewidth}{@{\extracolsep{\fill}}>{\raggedright\arraybackslash}p{31mm}ccc>{\raggedright\arraybackslash}p{95mm}@{}}
\toprule
 & \multicolumn{3}{c}{Attribute count} & \\
\cmidrule(lr){2-4}
iRAP category & Manual & Scored & Other & Targeted (scored) and excluded or constant attributes \\
\midrule
Road details and context$^{a}$ & 1 & 1 & 0 & \textbf{Scored:} carriageway. \\
Observed flow & 5 & 0 & 5 & \emph{Not in export (5):} observed flows for motorcycles, bicycles, pedestrians crossing, and pedestrians along driver and passenger sides. \\
Speed & 5 & 4 & 1 & \textbf{Scored:} speed limit, motorcycle speed limit, truck speed limit, speed management and traffic calming. \emph{Constant (1):} differential speed limits. \\
Mid-block attributes & 16 & 11 & 5 & \textbf{Scored:} number of lanes, lane width$^{b}$, curvature, median type, vehicle parking, grade$^{b}$, roadworks$^{b}$, delineation, street lighting, service road, centreline rumble strips$^{b}$. \emph{Not in export (5):} quality of curve, upgrade cost, skid resistance/grip, road condition, sight distance. \\
Roadside attributes & 7 & 7 & 0 & \textbf{Scored:} roadside object distance (driver and passenger sides), roadside object (driver and passenger sides), shoulder rumble strips, paved shoulder (driver and passenger sides). \\
Intersections & 5 & 3 & 2 & \textbf{Scored:} intersection type, intersection channelisation, property access points. \emph{Not in export (2):} intersection quality, intersecting road volume. \\
VRU facilities and land use & 13 & 10 & 3 & \textbf{Scored:} land use (driver and passenger sides), area type, pedestrian crossing on inspected road, pedestrian crossing on intersecting road, pedestrian fencing, sidewalk provision (driver$^{b}$ and passenger sides), facilities for bicycles$^{b}$, school zone warning. \emph{Constant (1):} facilities for motorised two-wheelers. \emph{Not in export (2):} pedestrian crossing quality, school zone crossing supervisor. \\
\midrule
Total & 52 & 36 & 16 & 38 attributes appear in the Victorian AusRAP export (36 scored, 2 constant); 14 are absent from the export (30 of the 36 vary on ThaiRAP). \\
\bottomrule
\end{tabular*}
\par\smallskip
\begin{minipage}{\linewidth}\footnotesize
VRU denotes vulnerable road user. $^{a}$Excludes 12 administrative and survey metadata fields in the manual (e.g., coder name, survey date, road name, distance and coordinates). External inputs required for Star Ratings, such as traffic volumes and operating speeds, also sit outside the 52 attributes. $^{b}$Constant on the external ThaiRAP corridor (6 of the 36 scored Victorian attributes), leaving 30 varying attributes for ThaiRAP accuracy, macro-F$_1$ and Weighted Score.
\end{minipage}
\end{table*}

Two properties of real-world road networks complicate automated coding even further. First, road attributes are heavily skewed toward a single common state: on the Victorian network examined here, nine of the 36 scored attributes take one dominant code in at least 95\% of segments (Section~\ref{sec:task}). A naive predictor can therefore achieve high aggregate accuracy while failing to flag rare road configurations, such as unusual intersections, narrow clearances or specialist crossings, that a human analyst most needs to review. Second, practical deployment rarely stays within one training survey. A model trained on one road network may be applied to unseen regions or neighbouring countries where road design, roadside vegetation, signage, camera geometry and local coding interpretations shift simultaneously.

To automate visual road assessment, earlier research relied primarily on supervised computer vision, especially convolutional neural networks (CNNs) trained to detect single roadside elements or to classify multiple iRAP attributes simultaneously from fixed label indices~\citep{kacan2020,kacan2024}. Although effective when large local training sets are available, conventional classifiers treat class labels as opaque integers disconnected from the written engineering definitions in the coding manual, and they require bespoke architectural modifications whenever an output schema changes. More recently, vision-language models (VLMs) have emerged as a flexible alternative. Pretrained on vast collections of paired images and text, VLMs combine a visual encoder with a language model so they can accept natural-language coding instructions, read embedded road signs, interpret contextual relationships across a scene and emit structured multi-attribute records in a single pass. In transport safety, early studies have used zero-shot prompting of proprietary VLMs to infer iRAP attributes without updating model weights~\citep{vroast,ameen2026}, while broader applications have used VLMs for traffic scene question answering~\citep{kuang_traffic-it_2025} and open-ended safety-factor discovery~\citep{tang_street_2026}.

Despite rapid progress, a clear research gap separates general-purpose VLM demonstrations from trustworthy, standard-compliant road safety assessment. Off-the-shelf zero-shot prompting relies entirely on generic pretraining and cannot absorb local engineering rules, country-specific traffic signs or subtle manual conventions without parameter updates. At the same time, prior transport VLM studies have largely evaluated proprietary models via cloud interfaces, scored free-text answers or downstream crash associations rather than exact prescribed iRAP code sets, or tested on random image splits where adjacent frames along the same road leak visual context between training and evaluation. Consequently, we still lack controlled evidence on whether compact, open-weights VLMs that can be run and fine-tuned locally improve upon zero-shot prompting and strong supervised vision baselines trained on the exact same street imagery and views, how much of their performance survives a move to an unseen geographical region or a different national iRAP programme, where their strengths sit across different kinds of engineering judgement, and how automated coders should be evaluated when a non-visual majority-class rule already achieves high headline scores.

Motivated by these gaps, this study asks four core research questions centred on automating an internationally recognised road safety standard. The first concerns local accuracy: given that zero-shot prompting ignores regional coding conventions while full model retraining is computationally prohibitive, can parameter-efficient fine-tuning enable compact open VLMs to code prescribed iRAP attributes accurately on geographically separated roads, and how do they compare against matched supervised vision baselines trained on the same corpus and camera views? The second concerns transferability: because road authorities often seek models that generalise beyond the survey used to train them, how well does a locally fine-tuned VLM preserve its coding performance when transferred without retraining to an external road corridor coded under another national programme, and are any gains over matched baselines reproducible across random training seeds and spatially correlated road blocks? The third concerns practical reliability and cost: across different types of road measurement, on which attributes do fine-tuned VLMs add genuine value, how well do they recover rare and moderately common classes without silently omitting supported codes, and what computational trade-offs accompany autoregressive decoding? The fourth concerns fair assessment: when extreme class imbalance inflates conventional weighted agreement scores, what evaluation design separates real visual skill from repetition of dominant training labels?

In answering these questions, the paper makes four linked contributions toward automated compliance with the iRAP standard. We do not propose a new general-purpose vision-language architecture or compare against specialised video-sequence systems that rely on continuous frame streams; instead, we focus on the design, fair evaluation and transfer behaviour of schema-conditioned coding from static street-level panoramas. First, we introduce and test a parameter-efficient fine-tuning framework that trains compact, open-weights VLMs directly on the official textual iRAP code definitions on a single 24\,GB accelerator, unifying vision-encoder, projector and language-model updates under completion-only prompt masking, rank-stabilised low-rank scaling and stochastic view dropout. View dropout trains a single set of weights to process both forward-only captures and three-view panoramas (forward, left and right), enabling seamless inference when side views are absent during external deployment, and we evaluate this framework in a controlled benchmark against three supervised CNN backbones trained on identical data, validation folds and camera views. Second, we provide multi-seed, leakage-controlled evidence on domain transfer from an Australian regional network (Victorian AusRAP) to an external Southeast Asian corridor coded under a separate national programme (ThaiRAP), explicitly decomposing transfer loss into majority-label shifts and directional coding conventions.

Alongside these primary findings, two further contributions address reliability and evaluation standards. Third, we diagnose the structural trade-offs of VLM-based coding by disaggregating performance across six attribute measurement types, contrasting exact accuracy against macro recall, emitted precision, rare-class coverage and decoding latency, and evaluating two targeted mitigations for rare-code omission: a slot-level class-weighted loss and a decoupled bank of linear classification heads fitted on the same frozen representations. Fourth, we propose a practical, reproducible evaluation protocol for automated iRAP pre-coders built around a prior-corrected skill score ($S^{*}$) that rescales weighted agreement relative to a same-row majority-class baseline, allowing fair comparisons across networks with different background distributions alongside strict fixed denominators, rare-code omission audits and multi-seed uncertainty checks.

The intended practical role of these models is an image-based first pass over visually inferable iRAP attributes, followed by human expert verification before formal use. This study does not estimate crash risk or validate Star Ratings, and the resulting models are research prototypes in a domain where operational automated data supply requires dedicated validation and accreditation~\citep{airap,airap_accreditation}. The remainder of the paper is structured as follows. Section~\ref{sec:related} reviews manual iRAP assessment, computer vision approaches, transport VLM studies and the technical foundations of fine-tuning, class imbalance and structured decoding. Section~\ref{sec:methods} presents the general, network-independent methodology and evaluation protocol. Section~\ref{sec:data} details the Victorian AusRAP and external ThaiRAP datasets, imagery alignment, leakage controls and concrete experimental configurations. Section~\ref{sec:results} presents and discusses the empirical findings, trade-offs and limitations, and Section~\ref{sec:conclusion} concludes with practical implications and directions for future research. Additional data-preparation and implementation details appear in Appendix~\ref{app:data}.

\section{Literature review}
\label{sec:related}

Research relevant to automated iRAP road-attribute coding spans three evolutionary stages of road safety assessment: traditional manual coding under standardised protocols, supervised computer vision applied to street-level imagery, and the recent emergence of vision-language models (VLMs). Understanding how each stage resolves earlier bottlenecks, and which limitations remain open, requires also examining the machine-learning methods that govern lightweight fine-tuning, long-tailed class imbalance and structured output decoding. This section reviews these streams in sequence, summarises the street-level imagery literature in Table~\ref{tab:lit_summary}, and synthesises the specific gaps addressed in this study.

\subsection{Traditional road safety assessment and manual iRAP coding}
\label{sec:rw-manual}

Conventional infrastructure safety management begins with historical crash records, identifying high-risk sites (often called black spots) or estimating statistical crash-prediction models from collision frequency and severity~\citep{kacan2024}. Although historical counts capture complex interactions between road users, vehicles and geometry, they are inherently reactive: crashes must accumulate before a location is flagged, and sparse collision counts on rural or low-volume roads produce noisy risk estimates. Proactive road safety assessment addresses this weakness by inspecting physical road design features independently of past crashes, enabling targeted interventions on newly constructed roads, upgraded corridors and networks where crash reporting is incomplete.

Among proactive frameworks, the International Road Assessment Programme (iRAP) provides a globally standardised protocol used across more than 100 countries through national initiatives such as AusRAP and ThaiRAP~\citep{irap}. Under standard practice, specially equipped survey vehicles capture geo-referenced panoramic or forward-facing road video. Trained human analysts then inspect the imagery offline at regular nominal intervals, typically 100-m segments (or 10-m intervals in finer local surveys), and manually assign discrete integer codes to each attribute in the iRAP Coding Manual~\citep{irap}. Those coded attributes capture cross-section geometry, speed limits, median and roadside hazards, intersection layouts, land use and vulnerable road user facilities (Table~\ref{tab:irap_overview}). Once coded, the records undergo peer, progress and independent quality checks before being uploaded alongside traffic volume, operating speed and crash-cost inputs to produce 1-to-5 Star Ratings and Safer Roads Investment Plans~\citep{irap}.

Manual coding sets the benchmark for regulatory accountability, yet it imposes severe operational limits. Specialist survey campaigns and accredited coding teams require substantial financial budgets and calendar time. Coding dozens of detailed attributes segment by segment is repetitive and cognitively demanding, creating vulnerability to coder fatigue and subjective disagreement on borderline engineering judgements~\citep{irap}. Consequently, national road agencies often restrict manual assessments to major highways and repeat them infrequently. Recognising the need to scale coverage while preserving global consistency, iRAP established the AiRAP framework and attribute accreditation pathways to govern automated conversion of imagery and geospatial sources into standardised road attributes~\citep{airap,airap_accreditation}. Automating this internationally recognised standard therefore offers direct practical relevance, provided automated outputs match the exact admissible code definitions rather than approximate descriptions.

\subsection{Street-level imagery and supervised computer vision}
\label{sec:rw-imagery}

The widespread availability of street-level imagery, including commercial archives such as Google Street View~\citep{anguelov2010}, has enabled computer vision researchers to extract environmental features at city and regional scales without dedicated field visits. One large body of transport literature links image-derived cues to composite indices or statistical crash analyses. For example, \citet{ito_assessing_2021} combine computer vision with street-view imagery across 34 indicators spanning five categories to assess bikeability in Singapore and Tokyo. In traffic safety modelling, \citet{cai_applying_2022} extract measures of drivers' visual environment, using semantic segmentation and depth estimates from roughly 15{,}000 Google Street View images in central Florida, to study speeding-related crashes. Extending this line of work to spatial heterogeneity, \citet{cui_multiscale_2025} incorporate semantic visual features from more than 228{,}000 street-view images in southeast Florida into a multiscale geographical random forest for crash modelling. These studies confirm that street imagery supplies detailed contextual information beyond conventional road inventories. However, their target outputs are aggregate indices or statistical associations with crash counts, where approximate visual proportions are sufficient.

Moving closer to engineering inventories, a second stream trains supervised deep learning models to detect or classify individual roadside assets. Using sequential street-view imagery from Alabama, \citet{sainju2020} combine convolutional neural networks (CNNs) with recurrent long short-term memory (LSTM) layers to map road safety features such as concrete barriers, metal crash barriers and rumble strips, exploiting the fact that neighbouring images along the same road tend to share continuous infrastructure. \citet{kwayu2022} develop a deep learning pipeline to classify intersection control types from panoramic street imagery for roadway model inventories. For rural highways, \citet{mashhadi2024} apply CNNs augmented with synthetic images from generative adversarial networks (GANs) to evaluate roadside safety factors under the United States Federal Highway Administration rating scheme, including guardrails, clear zones, rigid obstacles and sideslopes. While these single-purpose or narrow-scope systems reach strong accuracy on targeted assets, maintaining separate detectors and training pipelines for dozens of distinct road attributes becomes cumbersome for whole-standard assessment.

To automate prescribed multi-attribute coding directly, where every field must receive one exact admissible integer code from a formal manual, a third stream formulates iRAP coding as multi-task supervised classification. \citet{kacan2020} introduce an end-to-end architecture that passes survey imagery through a shared CNN backbone linked to separate linear classification heads, predicting 33 iRAP attributes simultaneously in one forward pass. To handle features of very different physical sizes, from narrow road markings to wide carriageways, their model applies spatial pyramid pooling, which aggregates visual evidence at multiple image scales. It also incorporates per-attribute attention pooling, allowing each attribute's head to weigh the specific spatial regions most relevant to its judgement (such as the outer verge for roadside hazards or the centreline for median types). Because rare safety hazards occur far less often than ordinary road states, the authors train with balanced cross-entropy, a modified classification loss that assigns higher penalty to errors on infrequent categories than on common ones. In their strongest configuration, the network reads three consecutive forward-facing frames captured along geo-referenced survey video, providing short-range motion and approach context that a single static image lacks.

In follow-on work, \citet{kacan2024} expand this multi-task framework to 43 visually assessable iRAP attributes on a 2{,}300-km geo-referenced video dataset in Bosnia and Herzegovina annotated at 10-m intervals. Three refinements distinguish this system. First, the convolutional backbone is pretrained on street-scene semantic segmentation so its internal features capture fine-grained, localised road elements rather than generic object categories. Second, it introduces multi-task recall-based dynamic loss weighting, an imbalance-aware training strategy that updates each class's loss weight dynamically according to its current false-negative rate during training; this prevents majority categories from dominating gradient updates while avoiding the excessive false positives caused by static inverse-frequency weights. Third, it adds a second-stage sequential enhancement module composed of per-attribute bidirectional LSTM networks that read local frame predictions across a wider temporal window along the video sequence, smoothing single-frame noise and capturing how attributes persist over neighbouring segments.

Together, supervised multi-task CNNs demonstrate strong within-region performance and very fast inference when trained on large, locally labelled survey datasets. Nonetheless, they carry important limitations. Every attribute code is represented strictly as a numeric class index, meaning the network gains no prior guidance from the textual engineering definitions in the iRAP manual and must learn every class boundary from labelled pixels alone. Moreover, altering the attribute set or deploying in a country with different road markings, signage or coding habits typically requires architectural updates or substantial new manual labelling. High-performing video pipelines such as \citet{kacan2024} also assume continuous, densely sampled survey video sequences, whereas public archival street-view captures are often sparse single-location panoramas.

\begin{table*}[!t]
\centering
\caption{Summary of representative studies using street-level imagery and vision-language models across transport and road-safety domains.}
\label{tab:lit_summary}
\scriptsize\setlength{\tabcolsep}{2.2pt}
\trcfit{\begin{tabular}{@{}>{\raggedright\arraybackslash}p{25mm}>{\raggedright\arraybackslash}p{23mm}>{\raggedright\arraybackslash}p{20mm}>{\raggedright\arraybackslash}p{21mm}>{\raggedright\arraybackslash}p{26mm}>{\raggedright\arraybackslash}p{22mm}>{\raggedright\arraybackslash}p{22mm}@{}}
\toprule
Study & Application domain & Standard / schema & Imagery \& input & Model paradigm & Evaluation focus & Transfer / imbalance \\
\midrule
\multicolumn{7}{@{}l}{\emph{Stream A: Street-level imagery for composite transport indicators and crash modelling}} \\
\citet{ito_assessing_2021} & Urban bikeability assessment & 34-indicator framework & Street-view (Singapore, Tokyo) & Computer vision segmentation / detection & Indicator index comparison & Two cities; no classifier transfer \\
\citet{cai_applying_2022} & Speeding-crash visual environment & Custom environmental measures & GSV ($\sim$15k images, Florida) & Segmentation, depth \& ML models & Crash association modelling & Within-region; no code schema \\
\citet{cui_multiscale_2025} & Spatial crash modelling & Semantic visual features & GSV ($\sim$228k images, Florida) & Semantic extraction + spatial random forest & Spatial crash prediction & Spatial heterogeneity; no transfer \\
\midrule
\multicolumn{7}{@{}l}{\emph{Stream B: Supervised computer vision for road assets and multi-attribute iRAP coding}} \\
\citet{sainju2020} & Roadside safety feature mapping & Custom barrier \& rumble features & Sequential street-view (Alabama) & Supervised CNN + LSTM & Feature classification accuracy & Spatial continuity; no cross-country \\
\citet{kwayu2022} & Intersection control inventory & MIRE control categories & Panoramic street imagery & Supervised deep learning & Control-type classification & Within-region inventory \\
\citet{mashhadi2024} & Rural roadside safety assessment & FHWA rating factors & Rural roadway imagery & GAN-augmented supervised CNN & Roadside hazard rating & GAN augmentation for imbalance \\
\citet{kacan2020} & Multi-attribute iRAP coding & iRAP (33 attributes) & 3 consecutive video frames & Multi-head CNN + pooling & Per-attribute accuracy / F$_1$ & Balanced cross-entropy; 1 network \\
\citet{kacan2024} & Multi-attribute iRAP coding & iRAP (43 attributes) & Continuous survey video (10\,m, B\&H) & Multi-head CNN + BiLSTM enhancement & Attribute recognition + scene benchmarks & Recall-based dynamic loss; 1 country \\
\midrule
\multicolumn{7}{@{}l}{\emph{Stream C: Vision-language models for transport, infrastructure and zero-shot iRAP coding}} \\
\citet{vroast} & Zero-shot iRAP coding (V-RoAst) & iRAP (52 attributes) & ThaiRAP frames (2{,}037, Thailand) & Proprietary VLMs (zero-shot) vs CNNs & Attribute classification & Unseen rare-class split; no tuning \\
\citet{ameen2026} & Prompt-based iRAP inference & iRAP (V-RoAst subset) & ThaiRAP survey frames & Proprietary VLMs (prompt optimised) & Accuracy, macro-F$_1$, token efficiency & Single-image; no weight tuning \\
\citet{keskar2025} & Road-scene VQA prompting & Driving VQA benchmark & Panoramic images + LiDAR BEV & Open VLM (prompting strategies) & Scene VQA accuracy & Prompt sensitivity; no fine-tuning \\
\citet{kuang_traffic-it_2025} & Traffic scene understanding & Open-ended QA (Traffic-IT) & 30k traffic images & Instruction-tuned VLMs (incl.\ LoRA) & Text similarity \& LLM judge & Random split; no fixed code schema \\
\citet{feng_automated_2026}$^{a}$ & Rail-vehicle identification (KAESP) & 24 rail-vehicle classes & Trackside / rail imagery & Prompt-refined VLMs (frozen weights) & Class-wise F$_1$ & Error-driven prompts; no tuning \\
\citet{tang_street_2026} & Road safety factor discovery (UrbanX) & Generated visual hypotheses & Street-view (Manhattan) & VLMs + crash-risk models vs ResNet/ViT & Expert audit, crash prediction, cost & Cross-domain transfer noted as future \\
\citet{fu2026roadside} & Roadside infrastructure perception & Retrieved standards & Urban roadside imagery & Open-vocab detector + LoRA VLM + RAG & Detection mAP \& attribute accuracy & Within-dataset; RAG standards \\
\citet{lu2026streetsenser} & Street-view sensing (StreetSenser) & Urban perception attributes & Street-view imagery & Fine-tuned 7B VLM (CoP) & Urban perception tasks & Generalisation vs larger VLMs \\
\citet{sadeghi2026roadside} & Highway roadside safety & Roadside hazard categories & Highway street imagery & Zero/few-shot VLMs vs CNNs & Feature identification accuracy & Cost/privacy discussion; no tuning \\
\midrule
\textbf{This study} & \textbf{Automated iRAP coding} & \textbf{iRAP (36 scored / 38 emitted)} & \textbf{GSV 1- \& 3-view + ThaiRAP} & \textbf{Fine-tuned open VLMs vs matched CNNs + prior} & \textbf{Accuracy, macro-F$_1$, $S^*$, recall, emitted prec., coverage, cost} & \textbf{LGA holdout + cross-country corridor + 3 seeds + rare-code audit} \\
\bottomrule
\end{tabular}}
\par\smallskip
\begin{minipage}{\linewidth}\footnotesize
Abbreviations: GSV, Google Street View; MIRE, Model Inventory of Roadway Elements; FHWA, Federal Highway Administration; B\&H, Bosnia and Herzegovina; BiLSTM, bidirectional long short-term memory; BEV, bird's-eye view; VQA, visual question answering; QA, question answering; ViT, vision transformer; RAG, retrieval-augmented generation; CoP, chain-of-perception; LGA, Local Government Area. $^{a}$Included as a transportation VLM precedent; uses rail imagery rather than street-view road imagery.
\end{minipage}
\end{table*}

\subsection{Vision-language models for transport and road infrastructure}
\label{sec:rw-vlm}

Recent multimodal foundation models offer a different interface for visual infrastructure auditing. Through visual instruction tuning, researchers connect a pretrained image encoder to a large language model and train the combined system on paired images, natural-language instructions and responses~\citep{llava}. This training teaches the model to answer arbitrary structured or descriptive queries about an image by following written task definitions rather than relying solely on hard-coded classification layers. Importantly for resource-constrained agencies, compact open-weights architectures such as PaliGemma demonstrate that much smaller models (around 3 billion parameters) can transfer effectively to specialised visual tasks when fine-tuned locally~\citep{paligemma}.

Early iRAP studies tested whether pretrained VLMs could perform road coding directly without any weight updates. V-RoAst frames iRAP coding as zero-shot visual question answering using two proprietary cloud models (Gemini-1.5-Flash and GPT-4o-mini) alongside VGG and ResNet baselines, and publicly releases the 2{,}037-frame ThaiRAP dataset used later in our external transfer test~\citep{vroast}. V-RoAst passes one prompt per image containing textual descriptions of all 52 iRAP attributes and requests a single JavaScript Object Notation (JSON) record, demonstrating end-to-end feasibility. However, it leaves all model weights frozen. This distinction matters operationally: without local weight updates, a model must rely strictly on generic pretraining knowledge and prompt phrasing, so it cannot adjust to local road appearances, national signage styles, non-contiguous code numbering or subtle manual conventions (such as side-of-road labelling rules under left-hand traffic). Building on the same dataset, \citet{ameen2026} evaluate prompt optimisation strategies for proprietary multimodal models, showing that trimming redundant prompt wording cuts token usage and improves coding stability. Similarly, \citet{keskar2025} examine prompting strategies for visual question answering on driving panoramas and show that responses remain sensitive to prompt formulation, with fine-grained spatial reasoning such as lane counting remaining difficult.

Parallel research applies VLMs to wider transport and infrastructure problems, varying widely in whether model weights are updated and how predictions are scored. In general traffic perception, Traffic-IT fine-tunes multimodal models on 30{,}000 traffic images (including a LoRA-tuned variant) and grades free-text responses using reference-text similarity metrics and model-based judges~\citep{kuang_traffic-it_2025}. In rail monitoring, KAESP keeps model weights frozen and instead refines system prompts iteratively from past classification errors for 24 rail-vehicle classes~\citep{feng_automated_2026}. Closer to road safety, UrbanX uses multimodal models on Manhattan street-view images to generate human-interpretable safety hypotheses and extract categorical visual indicators for crash-risk modelling, auditing 2{,}500 hypothesis-image pairs against domain experts, comparing against ResNet-50 and vision-transformer baselines, and profiling inference cost across model sizes~\citep{tang_street_2026}. Other infrastructure studies pair open-vocabulary object localisation with LoRA-tuned vision-language reasoning and retrieved engineering standards~\citep{fu2026roadside}, fine-tune a 7-billion-parameter model (StreetSenser) for multidimensional street-view urban perception~\citep{lu2026streetsenser}, or compare zero- and few-shot proprietary VLMs against conventional deep learning baselines on highway roadside safety features~\citep{sadeghi2026roadside}.

Across this growing body of work, task design and evaluation boundaries prevent direct score comparisons with standard iRAP coding. Free-text similarity, open-ended hypothesis discovery and downstream crash regression allow flexible phrasing or substitute correlated cues, whereas accredited iRAP coding demands exact agreement with a prescribed discrete code set on every field, and silently omitting a valid road-feature code is a measurable engineering failure. Moreover, none of these studies evaluates locally fine-tuned open VLMs on a programme's fixed iRAP code schema against matched supervised CNNs trained on the exact same imagery and views, under both a geographically disjoint regional holdout and an external cross-country corridor. Each of those design conditions is necessary for practical evidence: a fixed code schema verifies direct compatibility with an international standard; a geographically separated holdout prevents near-duplicate neighbouring frames along the same road from artificially inflating test accuracy; and matched baselines trained on identical rows isolate the contribution of the VLM architecture and pretraining from differences in training data volume or image resolution.

\subsection{Fine-tuning, class imbalance and structured decoding}
\label{sec:rw-adaptation}

Fine-tuning a pretrained VLM for a local iRAP coding standard raises three methodological challenges: updating model weights within realistic hardware budgets, mitigating severe class imbalance across rare safety features, and ensuring syntactically valid structured outputs. Throughout this paper, we use the term \emph{fine-tuning} rather than probability \emph{calibration} to describe updating pretrained neural network weights on labelled road imagery, keeping terminology precise because calibration in machine learning typically denotes post-hoc adjustment of predicted probabilities without retraining representations.

\paragraph{Parameter-efficient fine-tuning}
Updating all parameters of a VLM (full fine-tuning) demands large memory capacity to store gradients and optimiser states across billions of weights. Low-Rank Adaptation (LoRA) solves this constraint by freezing each original pretrained weight matrix $W_0$ and learning a compact additive correction $\Delta W = BA$, where $A$ and $B$ are two much smaller matrices of low inner dimension (rank) $r$~\citep{lora}. Because $r$ is small relative to the layer width, only a fraction of the parameters are trained while the broad visual and linguistic knowledge inside $W_0$ remains intact. Quantised LoRA (QLoRA) reduces memory further by storing the frozen base weights in compressed 4-bit precision (quantisation) while computing gradients and updating the small LoRA adapter weights in higher precision~\citep{qlora}. This makes it feasible to fine-tune compact open VLMs on a single 24\,GB graphics processing unit (GPU).

When scaling LoRA to larger ranks to capture complex multi-attribute mappings, weight scaling becomes important. Standard LoRA multiplies the learned update $BA$ by $\alpha / r$, where $\alpha$ is a constant scaling factor and $r$ is the chosen rank. As $r$ grows, dividing by $r$ shrinks the effective update magnitude and can slow learning or collapse gradient scale. Rank-stabilised LoRA (rsLoRA) replaces $\alpha / r$ with $\alpha / \sqrt{r}$, keeping feature and gradient magnitudes stable across ranks so higher-capacity adapters (such as $r = 64$) train reliably without degrading~\citep{rslora2023}. Although multi-adapter designs distribute heterogeneous tasks across multiple parallel LoRA modules~\citep{loramoe,modula,octavius}, training a single shared adapter for the complete iRAP record allows related attributes (such as divided carriageway, median type and lane count) to share one set of fine-tuned weights.

\paragraph{Long-tailed class imbalance and decoupled readouts}
Imbalanced visual recognition (often called long-tailed recognition) occurs when a few common categories supply the vast majority of training examples while many admissible categories appear infrequently, forming a long tail~\citep{zhang2023survey}. Road safety surveys exhibit this pattern sharply: undivided roads without roadworks, fencing or school zones make up most 100-m segments, whereas high-severity exceptions such as staggered intersections or temporary work zones are rare. Under ordinary cross-entropy loss, every training example carries equal weight. Deep models therefore lower their total training error most rapidly by steering decision boundaries toward frequent classes, assigning larger weight magnitudes and bias values to common labels while predicting rare classes infrequently or never at all.

Three established families of mitigation address this bias: class-balanced losses that up-weight errors on underrepresented categories according to sample frequency~\citep{cui2019}, logit adjustment that shifts predicted class scores using training-set prior probabilities~\citep{menon2021}, and decoupled training~\citep{kang2020}. The decoupling finding is particularly relevant to VLM coding. Evaluating convolutional backbones across three benchmark long-tailed image datasets (ImageNet-LT, Places-LT and iNaturalist 2018), \citet{kang2020} separated training into two stages: learning the visual feature representation first, and training or re-normalising the final linear classifier layer second. They demonstrated that standard natural (instance-balanced) sampling produces strong, generalisable visual features even under severe class skew; the bias against rare categories sits primarily in the final classifier layer, where head classes accumulate larger weight norms. Freezing the learned backbone and retraining only the linear classifier with balanced sampling, or rescaling its weight norms, markedly lifted tail-class accuracy without altering the underlying representation.

By analogy, a fine-tuned VLM inspecting a street scene may already distinguish a rare roadside barrier or pedestrian crossing inside its internal hidden representation, yet still default to emitting the dominant majority-code digit when generating text token by token. Comparing two readouts on the exact same frozen fine-tuned weights, namely autoregressive token generation versus a bank of independent per-attribute linear classification heads fitted on the model's hidden state, therefore offers a direct diagnostic of how much rare-class omission arises from generative decoding versus the learned visual features themselves.

\paragraph{Structured decoding and guided generation}
When a VLM outputs a structured record such as a JSON object containing 38 attribute codes, it generates text one token at a time from its full vocabulary. Under unconstrained decoding, a base zero-shot model can misspell field names, omit syntax punctuation or invent integer codes outside the coding manual. In the iRAP schema, for instance, nine attributes have non-contiguous code sets, and speed limits use odd integers only (e.g., codes 1, 3, 5 and so on), so printing an even number such as code~4 yields an invalid record. Guided (grammar-constrained) generation~\citep{outlines} eliminates syntactic violations by compiling the target schema into a finite-state machine and masking the language model's next-token logits at each decoding step, assigning zero probability to any token that cannot legally continue the schema or admissible code list. Every generated record is therefore guaranteed to parse. Structural compliance, however, does not guarantee visual accuracy: a grammar-constrained model can still legally repeat code~1 (``not present'') for every road segment while ignoring the image altogether. Evaluating exact field accuracy alongside grammar-constrained probes isolates whether errors stem from output formatting or from genuine lack of road-safety knowledge.

\subsection{Synthesis and research gaps}
\label{sec:rw-gaps}

Together, these streams trace a progression from manual inspection to task-specific supervised vision and then to schema-conditioned VLMs, while exposing four unresolved gaps that motivate this study. First, prior VLM research in iRAP relies on zero-shot prompting of proprietary models without local weight updates~\citep{vroast,ameen2026}, leaving untested how far parameter-efficient fine-tuning of compact open VLMs improves compliance with an official, internationally recognised road safety standard. Second, existing studies rarely benchmark fine-tuned VLMs head-to-head against modern, validation-tuned supervised CNN backbones trained on identical static street-view panoramas, splits and multi-view inputs, making it difficult for road agencies to judge whether VLMs justify their higher inference cost. Third, geographical and cross-programme transfer remains largely unverified under strict leakage control, spatial block resampling and multi-seed replication, even though real-world deployment frequently moves across regions, camera systems and national coding conventions. Fourth, aggregate accuracy and unadjusted weighted agreement scores mask long-tailed class omission, where rare but safety-critical codes are never predicted at all. The present study uses published fine-tuning, weighting and decoding building blocks rather than proposing a new base algorithm; its contribution lies in unifying them into a multi-view, standard-compliant iRAP coding framework and conducting a controlled, multi-seed evaluation of local accuracy, cross-country transfer, rare-code reliability and inference cost.

\section{Methodology}
\label{sec:methods}

This section defines the general, network-independent methodology for automated iRAP road-attribute coding from street-level imagery. It formulates the prescribed multi-attribute prediction task, details the parameter-efficient fine-tuning framework for open vision-language models (VLMs), specifies the matched baseline classes, explains decoding and decoupled readout mechanisms, and establishes the imbalance-aware evaluation protocol and statistical inference framework. Application of this methodology to the Victorian AusRAP and external ThaiRAP datasets, together with concrete checkpoints, split counts and hyperparameter choices, appears in Section~\ref{sec:data}.

\subsection{Problem formulation}
\label{sec:formulation}

Let a road network be partitioned into nominally uniform evaluation segments indexed by $i \in \{1,\dots,N\}$ (100\,m under standard iRAP coding). Each segment is represented by a set of $V$ street-level views $\mathbf{x}_i$, ordered by camera direction (for example, $V=1$ for a forward-facing view alone, or $V=3$ for paired forward, left and right perspective crops rendered from a panorama). Let $\mathcal{A}$ denote the set of target road attributes drawn from the coding manual. Each attribute $a \in \mathcal{A}$ has a finite, prescribed admissible set of discrete integer codes $\mathcal{C}_a$.

The goal of an automated coder $f$ is to map segment imagery $\mathbf{x}_i$, conditioned where applicable on a textual schema specification $\mathcal{T}$ that enumerates every attribute name, side convention and admissible code definition, to a structured record of predicted integer codes $\hat{\mathbf{y}}_i = (\hat{y}_{ia})_{a\in\mathcal{A}}$. In the terminology used throughout this paper, a \emph{code} is a single integer value assigned to one attribute, and an \emph{attribute-code class} (\emph{class} for short) is an ordered pair $(a, c)$ with $c \in \mathcal{C}_a$. An evaluated segment or survey frame is termed a \emph{row}, and one attribute entry of one row is termed a \emph{cell}.

Because iRAP attributes mix diverse forms of engineering judgement, analysing aggregate scores alone can conceal where a model excels or fails. To structure error analysis, scored attributes are partitioned into six measurement-type groups according to the kind of answer required: binary presence indicators, ordered spatial measurement bands (width, distance or geometry), discrete counts of visible features, posted regulatory speed values, ordered qualitative provision grades, and named road-feature categories. Attributes recorded separately for opposite sides of the carriageway follow an explicit left- or right-hand-traffic side convention specified in the text instruction so that directional labels cannot be confused from pixel appearance alone.

\subsection{Parameter-efficient fine-tuning of vision-language models}
\label{sec:models}

In our framework, a compact open-weights VLM ingests the segment imagery $\mathbf{x}_i$ together with the schema prompt $\mathcal{T}$ and generates the full multi-attribute record in one forward pass, rather than issuing a separate query per attribute. To keep training feasible on a single local accelerator while preserving pretrained visual and linguistic knowledge, base weights remain frozen and parameter updates are confined to low-rank adapter matrices (\emph{adapters}) injected into selected projection layers. Throughout, we distinguish four modular design elements combined across our fine-tuning recipes:

\begin{enumerate}
\item \emph{Baseline single-view QLoRA fine-tuning (original recipe).} Pretrained language-model weights are stored in 4-bit quantised precision and updated through standard low-rank adapters ($\Delta W = (\alpha / r)\, B A$) attached to attention and multilayer-perceptron (MLP) projections, while the vision encoder remains frozen~\citep{lora,qlora}. In the baseline formulation, next-token cross-entropy loss is computed over the full sequence, including both prompt tokens and output tokens, and the model reads a single forward view ($V=1$).
\item \emph{Completion-only prompt masking.} Because $\mathcal{T}$ enumerates every admissible code in full (roughly 1{,}000 tokens per example), keeping prompt tokens inside the loss allocates substantial gradient capacity to predicting fixed instruction text rather than road-attribute codes. Prompt masking zeroes out loss contributions on all prompt tokens so that gradients reflect only the predicted attribute record (completion-only loss).
\item \emph{Class-weighted slot loss.} Standard unweighted cross-entropy penalises every token equally, reinforcing dominant-class bias on skewed road attributes. The class-weighted objective identifies the exact digit tokens encoding each attribute's value and scales their cross-entropy loss by a capped inverse-frequency weight $w_{a,c}$ derived strictly from training-set class proportions $\pi_{a,c}$ (explicit formula in Appendix~\ref{app:objective}). Normalising weights so that their frequency-weighted mean within each attribute equals one preserves overall gradient scale while increasing gradient signal for rare codes.
\item \emph{Multi-view rank-stabilised fine-tuning with view dropout (tuned recipe).} To increase representational capacity and incorporate side-of-road context without training separate models for every camera configuration, the tuned recipe combines four changes: rank-stabilised LoRA (rsLoRA), which replaces $\alpha/r$ scaling with $\alpha/\sqrt{r}$ so higher-rank adapters train stably~\citep{rslora2023}; extension of adapters to the vision encoder and cross-modal projector alongside the language layers; completion-only prompt masking on native-resolution frames; and \emph{stochastic view dropout}, which randomly drops left and right perspective views for a fixed fraction of training examples, presenting the forward view alone. View dropout allows a single fine-tuned adapter to operate in both three-view and forward-only modes at test time, supporting direct controlled evaluation of side views and seamless transfer to external surveys where only forward frames exist.
\end{enumerate}

To keep experimental terms unambiguous across sections, the \emph{view setting} is what a model reads for one segment (either forward view alone or three views: forward, left and right). An \emph{arm} is one model backbone trained under one recipe and evaluated in one view setting across its training seeds. A \emph{run} is one random-seed instance of an arm, and a \emph{variant} changes a single recipe component relative to a control. A VLM is termed \emph{fine-tuned} under any recipe with weight updates and \emph{tuned} strictly under the full multi-view rsLoRA recipe.

\subsection{Reference baselines}
\label{sec:baselines}

Evaluating an automated iRAP coder against zero-shot prompting alone can overstate gains when attribute distributions are heavily skewed. Two classes of reference baseline anchor performance on identical evaluation rows:

\begin{itemize}
\item \emph{Non-visual label-only prior.} The label-only prior (the \emph{prior} for short) ignores the image entirely and outputs each attribute's most frequent code observed in a distribution-preserving training set. Because it depends solely on training labels, it requires no test imagery and is a deployable lower-bound reference that any useful visual coder must beat.
\item \emph{Multi-head supervised convolutional baselines.} Following the multi-task iRAP paradigm~\citep{kacan2020}, each convolutional neural network (CNN) baseline pairs a shared pretrained convolutional backbone with one independent linear classification head per attribute, outputting all attribute predictions simultaneously. For multi-view segments, views are processed and fused into the shared representation before classification. To ensure fair comparison, matched CNN backbones are trained on the exact same training corpus, validation fold, evaluation manifest, view settings and training seeds as the fine-tuned VLMs, with optional class-weighted cross-entropy refits using the same slot weights to test whether imbalance weighting affects CNNs similarly to VLMs.
\end{itemize}

\subsection{Decoding, readouts and output checks}
\label{sec:decoding}

The text instruction $\mathcal{T}$ enumerates every admissible code per attribute because numeric iRAP code mappings include non-contiguous values and cannot be inferred reliably from attribute names alone (Appendix~\ref{app:decoding}). At inference, the VLM produces the structured record using greedy, free-form token decoding (no stochastic sampling). Every attribute field is scored independently against $\mathcal{C}_a$; any missing value or code outside $\mathcal{C}_a$ is counted as wrong and is never coerced to the nearest valid code. Complete-record syntactic validity is tracked only as a secondary diagnostic.

To test whether low zero-shot accuracy reflects syntax errors rather than a deficit in visual road knowledge, the protocol pairs free-form decoding with a diagnostic grammar-constrained decoding probe built on finite-state logit masking~\citep{outlines}, which enforces syntactic and admissible-code compliance at every generated token step. In addition, before running full-corpus decoding on any tuned VLM seed, a fast 40-row distinct-record probe checks how many unique predictions the checkpoint produces; this guards against silent adapter collapse in which a checkpoint emits one identical, syntactically valid record regardless of the input image (Appendix~\ref{app:mvrecipe}). Collapsed seeds are reported transparently and excluded rather than silently replaced.

To probe whether rare-code omission stems from the learned internal representation or from autoregressive token generation, the framework includes a post-hoc \emph{dual readout} diagnostic inspired by decoupled long-tailed learning~\citep{kang2020}. Holding a fine-tuned VLM's weights fixed, a bank of independent per-attribute linear classification heads (fitted with plain or logit-adjusted cross-entropy) is trained on the hidden state of the final prompt token and evaluated on the test sets. Because the linear heads are freshly fitted classifiers, comparing them with generated text evaluates a joint change of readout mechanism and classification objective on identical frozen features.

\subsection{Evaluation metrics and protocol}
\label{sec:measures}

The evaluation protocol applies strict, fixed-denominator scoring across every expected field so that a model cannot inflate accuracy by abstaining on hard scenes. Denominators and the universe of supported classes are fixed from each test set's full ground truth before any model is scored. A missing or unparsed record is scored as wrong on every attribute field (the \emph{strict rule}). Any auxiliary diagnostic that omits unparsed records is explicitly labelled as an answered-field or answered-row score.

\emph{Accuracy} is exact-code match averaged equally across scored attributes in $\mathcal{A}$. Because some iRAP attributes are ordered bands where near-miss errors are less severe than extreme errors, we also compute a study-defined distance-weighted agreement metric, the \emph{Weighted Score} $S_{\mathrm{DW}}$, using attribute-specific error matrices $W^{(a)} \in [0,1]^{|\mathcal{C}_a|\times|\mathcal{C}_a|}$:
\begin{equation}
\begin{aligned}
s_{ia} &= \begin{cases}
1-W^{(a)}_{y_{ia},\hat y_{ia}}, & \hat y_{ia}\in\mathcal{C}_a,\\
0, & \text{missing or inadmissible prediction},
\end{cases}\\[3pt]
S_{\mathrm{DW}}^{(a)} &= \frac{1}{N_a}\sum_{i=1}^{N_a}s_{ia},
\qquad
S_{\mathrm{DW}} = \frac{1}{|\mathcal{A}|}\sum_{a\in\mathcal{A}}S_{\mathrm{DW}}^{(a)},
\end{aligned}
\label{eq:weighted_score}
\end{equation}
where $y_{ia}$ and $\hat y_{ia}$ are the ground-truth and predicted codes for row $i$ and attribute $a$, $\mathcal{C}_a$ is the admissible code set, and $N_a$ is the expected row count. This measure includes no chance correction and carries no crash-risk or training-loss weights. Because severe class skew allows even the non-visual prior to obtain a high raw $S_{\mathrm{DW}}$, raw $S_{\mathrm{DW}}$ is treated as secondary to exact accuracy.

To place test sets with different background label distributions on a common, interpretable scale, we introduce the \emph{prior-corrected Weighted Score} $S^{*}$, defined as the fraction of the label-only prior's shortfall from a perfect Weighted Score ($1.0$) that a model closes. Letting $P^{(a)}$ denote the prior's Weighted Score on attribute $a$ over the exact same rows and $P$ its mean over $\mathcal{A}$,
\begin{equation}
S^{*}=\frac{\sum_{a\in\mathcal{A}}\bigl(S_{\mathrm{DW}}^{(a)}-P^{(a)}\bigr)}{\sum_{a\in\mathcal{A}}\bigl(1-P^{(a)}\bigr)}=\frac{S_{\mathrm{DW}}-P}{1-P}.
\label{eq:weighted_skill}
\end{equation}
Under this standard skill-score formulation, $S^{*}=0$ denotes performance equal to the non-visual prior, $S^{*}=1$ denotes perfect agreement, and $S^{*}<0$ denotes performance worse than ignoring the image. Equation~\eqref{eq:weighted_skill} mirrors Cohen's kappa~\citep{cohen1960} with the deployable training prior replacing chance agreement, or a meteorological forecast skill score replacing climatology. Within any single test set, every compared model shares $P$, so differences in $S^{*}$ are positive rescalings of differences in $S_{\mathrm{DW}}$ with identical interval verdicts; across test sets with shifting majority frequencies, $S^{*}$ enables direct comparison of skill gained beyond the training prior.

To audit performance beyond dominant codes, the protocol defines class-level and transfer-oriented metrics as follows. The \emph{test examples} of a class $(a,c)$ are the rows whose true code for attribute $a$ is $c$. A class is \emph{supported} if it appears at least once in the test set's ground truth, and \emph{never-emitted} if a model predicts it on zero rows (a class counts as emitted even if every prediction of it is incorrect). \emph{Macro-F$_1$}, \emph{macro precision} and \emph{macro recall} average over the classes with at least 20 test examples (99 of the 176 on Holdout-region), first within each attribute and then across attributes; missing predictions count as false negatives, and a never-emitted class above this support threshold receives zero precision. To distinguish low precision caused by omitting classes from precision on predicted classes, \emph{emitted precision} averages over the classes of that support that a model emits. \emph{Tail recall} evaluates recall on the classes with fewer than 20 test examples (the other 77 on Holdout-region), averaged within and then across attributes. Three coverage metrics describe breadth across all supported classes: \emph{class coverage} (the share emitted at least once), the \emph{never-emitted count} (the number never predicted), and \emph{ever-correct coverage} (the share predicted correctly at least once).

For cross-region transfer diagnosis, every scored cell is partitioned into \emph{prior-right} (where the source-network training majority matches the true code) and \emph{prior-wrong} (where it differs). Reporting accuracy on both subsets alongside \emph{prior adherence} (the share of predictions matching the source training majority) exposes whether a transferred model genuinely reads visual features or relies on carried-over majority defaults. Finally, computational cost is tracked via \emph{decode time}, measured in wall-clock seconds per segment at each model's recorded inference batch size (covering all $V$ views per segment), alongside projected network-scale GPU-hours.

\subsection{Statistical comparison and replication framework}
\label{sec:inference}

Road segments along the same corridor share pavement, signage, geometry and coding context, violating the independence assumptions of row-level confidence intervals. Uncertainty estimates therefore use paired percentile cluster bootstraps that resample spatial clusters under one common resampling plan shared by both compared models~\citep{cameron2008}. On regional networks, clusters are complete road groups (both carriageways together); on densely sampled external survey corridors exhibiting strong spatial autocorrelation between consecutive points, clusters are formed as contiguous chainage blocks within survey sections. A \emph{conditional} interval holds trained model weights fixed at one saved seed and therefore quantifies uncertainty over test roads rather than variation across random training initialisations.

Because transfer across regions can exhibit substantial variance across training runs, principal head-to-head comparisons replicate each arm across multiple random training seeds and apply four hierarchical \emph{checks} to every model contrast:
\begin{enumerate}
\item \emph{Seed-matched cluster bootstrap (seed-matched mean):} pairs seed $s$ of the VLM with seed $s$ of the CNN, averages the paired per-seed differences, and resamples test clusters.
\item \emph{Seed-random cluster bootstrap:} resamples both test clusters and the available training seeds of each model family simultaneously, capturing joint data and initialisation uncertainty.
\item \emph{Welch's $t$-interval:} compares the two independent sets of per-seed metric means across the two model families with test rows held fixed.
\item \emph{Paired $t$-interval:} constructs the $t$-interval on the seed-matched per-seed differences with test rows held fixed. For three training seeds ($df=2$), this equals the mean difference plus or minus $t_{0.975,2}=4.3027$ times the sample standard deviation divided by $\sqrt{3}$. Because seed numbering across distinct architectures is arbitrary, the paired interval is always read beside Welch's $t$.
\end{enumerate}

Checks~1 and~2 constitute \emph{the two resampling checks} (resampling test clusters), whereas checks~3 and~4 constitute \emph{the seed-only checks} (measuring spread across training seeds on fixed test rows). A lead \emph{holds} at a check when that check's 95\% confidence interval \emph{excludes zero}. It holds \emph{at every check} when all four intervals exclude zero, \emph{at the two resampling checks} when the first two do, and \emph{on the seed-matched mean only} when the first alone does. With only a small number of training seeds, a contrast is termed \emph{resolved} only when both its seed-random bootstrap interval and its seed-only interval (Welch's $t$ when both sides vary independently across seeds, paired $t(2)$ otherwise) exclude zero; all other contrasts remain unresolved, and single-seed comparisons remain descriptive even when a cluster bootstrap excludes zero.

For within-backbone fine-tuning checks (each fine-tuned model against its own zero-shot base model across individual attributes) and measurement-type breakdowns, two-sided $p$-values are adjusted for multiple comparisons using the sequential Holm procedure~\citep{holm1979} within each defined family, test set, metric and check. For cross-region transfer drop analyses comparing accuracy degradation between a home holdout and an external corridor, the loss difference is expressed as a \emph{drop difference}, $(\mathrm{VLM} - \mathrm{CNN})_{\text{home}} - (\mathrm{VLM} - \mathrm{CNN})_{\text{external}}$, so positive and negative signs track which model retains more performance under domain shift. Where external survey frames are autocorrelated, any contrast whose contiguous-block bootstrap interval includes zero is not reported as a lead or deficit.

\section{Data and experimental setup}
\label{sec:data}

\begin{figure*}[!t]
\centering
\begin{tikzpicture}[x=1mm,y=1mm,font=\footnotesize,
  >={Stealth[length=1.8mm]},
  shared/.style={draw=black!65,rounded corners=2pt,fill=black!4,align=center,
                 text width=150mm,minimum height=14mm,inner sep=3pt},
  single/.style={draw=blue!55!black,rounded corners=2pt,fill=blue!4,align=center,
                 text width=69mm,minimum height=19mm,inner sep=3pt},
  multi/.style={single,draw=teal!65!black,fill=teal!5},
  view/.style={draw=black!60,line width=0.4pt,inner sep=0pt,outer sep=0pt},
  vlabel/.style={anchor=south,fill=white,fill opacity=0.85,text opacity=1,
                 inner sep=1pt,font=\scriptsize,yshift=0.3mm},
  flow/.style={->,semithick,draw=black!65}]
\node[shared] (data) at (78,0) {\textbf{Common data preparation}\\
Victorian AusRAP labels + street imagery near the survey date\\
LGA-separated splits and 36 scored attributes};
\node[single] (singledata) at (38,-24) {\textbf{(a) Single-view study}\\
Natural-train with 4{,}493 forward images\\
Tail-train with 4{,}492 forward images, trained separately};
\node[multi] (multidata) at (118,-24) {\textbf{(b) Multi-view study}\\
Union corpus of 7{,}561 segments\\
6{,}931 for training and 630 for validation};
\draw[flow] (data.south) -- (78,-11) -| (singledata.north);
\draw[flow] (78,-11) -| (multidata.north);
\node[view] (forward) at (38,-47.5) {\includegraphics[width=24mm,height=18mm]{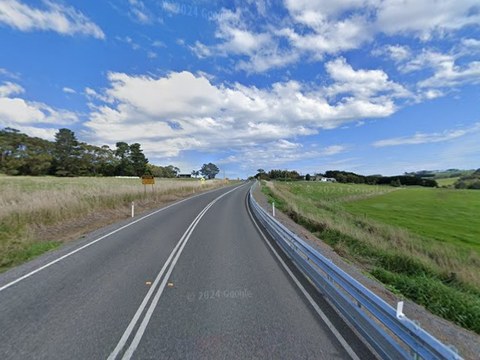}};
\node[view] (left) at (93,-47.5) {\includegraphics[width=24mm,height=18mm]{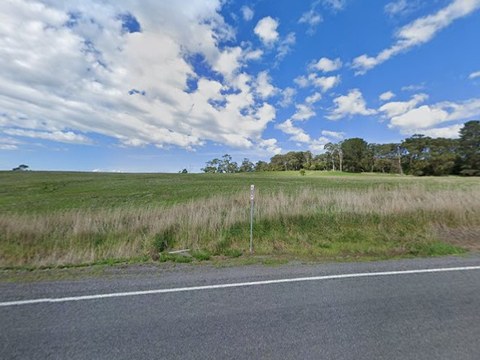}};
\node[view] (front) at (118,-47.5) {\includegraphics[width=24mm,height=18mm]{figures/fig1_example_fwd.jpg}};
\node[view] (right) at (143,-47.5) {\includegraphics[width=24mm,height=18mm]{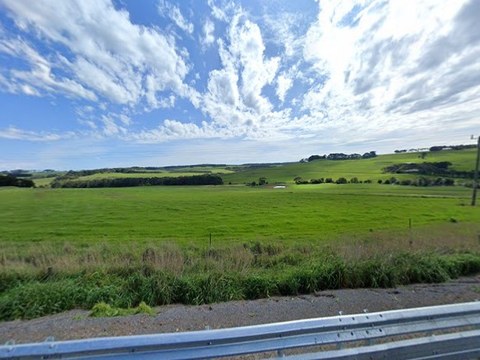}};
\node[vlabel] at (forward.south) {$\uparrow$ Forward};
\node[vlabel] at (left.south) {$\leftarrow$ Left};
\node[vlabel] at (front.south) {$\uparrow$ Forward};
\node[vlabel] at (right.south) {$\rightarrow$ Right};
\draw[flow] (singledata.south) -- (forward.north);
\draw[flow] (multidata.south) -- (front.north);
\draw[flow] (118,-36.3) -| (left.north);
\draw[flow] (118,-36.3) -| (right.north);
\node[single,minimum height=29mm] (singlemodels) at (38,-77) {
\textbf{Fine-tuning and comparisons}\\
Three VLMs as base models and with rank-16 QLoRA\\
ResNet-50, VGG-16 and the label-only prior\\
Objective study of prompt masking and class weights\\
Dual readout by linear heads on fine-tuned weights};
\node[multi,minimum height=29mm] (multimodels) at (118,-77) {
\textbf{Tuned recipe and matched benchmark}\\
Three VLMs with rank-64 rsLoRA and view dropout\\
Prompt masking, with forward-only arms as controls\\
Matched ResNet-50, VGG-16 and ConvNeXt-Tiny};
\draw[flow] (forward.south) -- (singlemodels.north);
\draw[flow] (front.south) -- (multimodels.north);
\draw[flow] (left.south) |- (118,-59.5);
\draw[flow] (right.south) |- (118,-59.5);
\node[single,minimum height=15mm] (singleeval) at (38,-104) {
\textbf{Evaluation}\\
Holdout-region + ThaiRAP};
\node[multi,minimum height=15mm] (multieval) at (118,-104) {
\textbf{Evaluation}\\
Holdout-region + ThaiRAP\\
ThaiRAP provides forward views only};
\draw[flow] (singlemodels.south) -- (singleeval.north);
\draw[flow] (multimodels.south) -- (multieval.north);
\node[shared,minimum height=17mm] (scores) at (78,-128) {
\textbf{Common outputs and measures}\\
VLMs emit 38 fields, scored on 36 varying Victorian or 30 varying ThaiRAP attributes\\
Accuracy $\cdot$ Weighted Score $\cdot$ $S^{*}$ $\cdot$ macro-F$_1$ $\cdot$ class coverage $\cdot$ decode time};
\draw[flow] (singleeval.south) -- (38,-115) -| (scores.north);
\draw[flow] (multieval.south) -- (118,-115) -| (scores.north);
\end{tikzpicture}
\caption{Overview of the single-view and multi-view experimental studies (Street View imagery \copyright~Google, captured September 2022).}
\label{fig:pipeline}
\end{figure*}

This section applies the methodology of Section~\ref{sec:methods} to road safety coding data from Victoria, Australia, and an external evaluation corridor in central Thailand. Figure~\ref{fig:pipeline} illustrates the two study tracks built from the common data-preparation pipeline: a single-view study comparing baseline fine-tuning, sampling, loss objectives and dual readouts, and a multi-view study evaluating the tuned rsLoRA recipe against matched convolutional backbones.

\subsection{Victorian AusRAP dataset and attribute scope}
\label{sec:task}

The primary label source is the 2022 to 2023 Victorian AusRAP export, which contains 245{,}128 coded nominally 100-m segments organised into 911 road groups (each road with both carriageways combined) across all 80 Victorian Local Government Areas (LGAs). As summarised against the full 52-attribute iRAP Coding Manual in Table~\ref{tab:irap_overview}, the export provides 38 attributes; the remaining 14 attributes are absent from the release, comprising mostly dynamic survey-time observed flows, quality judgements and external traffic-volume estimates. Two of the 38 exported attributes (differential speed limits and facilities for motorised two-wheelers) take a single constant code across the entire dataset. Consequently, all models predict 38 fields per segment and evaluation scores the 36 varying attributes (260 total schema-permitted attribute-code pairs across the 38 fields, of which 176 are realised across the 36 scored attributes on the primary Victorian holdout). Table~\ref{tab:measurement_groups} assigns the 36 scored attributes to the six measurement-type groups defined in Section~\ref{sec:formulation}.

\begin{table}[!htbp]
\centering
\caption{Measurement-type groups covering the 36 scored Victorian attributes.}
\label{tab:measurement_groups}
\footnotesize\setlength{\tabcolsep}{2.5pt}
\begin{tabular*}{\linewidth}{@{\extracolsep{\fill}}p{25mm}c>{\raggedright\arraybackslash}p{31mm}p{80mm}@{}}
\toprule
Group & No. & Answer type & Attributes \\
\midrule
Binary presence & 9 & Two admissible categories, usually presence or absence & area type, centreline rumble strips, shoulder rumble strips, intersection channelisation, delineation, street lighting, pedestrian fencing, speed management and traffic calming, service road \\
Spatial measurement & 7 & Ordered width, distance or geometry band & lane width, paved shoulder on the driver side, paved shoulder on the passenger side, roadside object distance on the driver side, roadside object distance on the passenger side, grade, curvature \\
Count & 2 & Number of visible features & number of lanes, property access points \\
Regulatory value & 3 & Posted speed value & speed limit, motorcycle speed limit, truck speed limit \\
Qualitative grade & 6 & Ordered quality or extent of provision & vehicle parking, roadworks, school zone warning, sidewalk provision on the driver side, sidewalk provision on the passenger side, facilities for bicycles \\
Named category & 9 & Road-feature or feature-type category & carriageway, land use on the driver side, land use on the passenger side, median type, roadside object on the driver side, roadside object on the passenger side, intersection type, pedestrian crossing on the inspected road, pedestrian crossing on the intersecting road \\
\bottomrule
\end{tabular*}
\end{table}

Ten attributes are coded separately for the driver and passenger sides. Because Australia drives on the left, on divided carriageways the driver side denotes the median side and the passenger side denotes the outer verge (verified directly from export sidewalk frequencies in Appendix~\ref{app:harmonisation}). The text prompt specifies this convention explicitly because it affects both carriageway interpretation and left/right perspective views. Class imbalance in the full export is severe: five of the 36 scored attributes are at least 98.7\% single-class, nine are at least 95\% single-class, and the mean majority-class share across attributes is 79.2\%.

\subsection{Street imagery and temporal alignment}
\label{sec:imagery}

Because AusRAP labels record road conditions on each segment's survey date, archival imagery must be matched close in time to avoid comparing outdated scenes against upgraded roads. For each candidate segment midpoint, we enumerate available Google Street View panoramas~\citep{anguelov2010}, select the capture closest to the survey date within a tolerance of plus or minus 24 months, and retrieve zoom-2 tiles by panorama identifier through the Map Tiles API under the Google Maps Platform terms~\citep{googletiles_policy,googlemaps_terms}.

Overall image availability constrains sample coverage more strongly than the temporal tolerance. Among screened Victorian segments, 63.8\% had an available panorama within 24 months. Retrievability is 88.9\% in major urban areas, 72.5\% in other urban areas and 56.1\% in rural areas, defining the imaged road subpopulation that this study represents. From the drawn samples, 11{,}161 candidate segments yielded 11{,}144 segments with usable imagery (crop rendering, field of view and positional offsets are recorded in Appendix~\ref{app:harmonisation}).

\subsection{Training corpora, holdouts and leakage control}
\label{sec:corpora}

Consecutive 100-m segments along the same corridor are frequently near-duplicates visually, so random segment-level splitting would leak road appearance between training and evaluation. We first thinned the 245{,}128-segment export to 500\,m along-road spacing (48{,}889 segments), re-thinned 22 depleted rare classes at 200\,m spacing, and force-included the 33 rarest classes. This produced a 51{,}279-segment sampling pool in which every class realised in the primary regional holdout retains at least two training examples. Data splits are assigned by whole LGA, ensuring that both opposing carriageways of any divided road within an LGA stay inside the same split and that no test set shares a segment or panorama identifier with either training corpus (stratification variables and the reverse-direction audit appear in Appendix~\ref{app:harmonisation}).

Two equal draws of 4{,}500 segments from the training LGAs, yielding 4{,}493 and 4{,}492 usable forward images, form the training corpora of the single-view study (Table~\ref{tab:corpus}). Because Table~\ref{tab:corpus} counts distinct codes across all 38 exported attributes, each count is two higher than the 36-attribute scored class count analysed in Section~\ref{sec:results} (for example, 178 versus 176 on Holdout-region). \emph{Natural-train} is a distribution-preserving random draw whose code frequencies mirror the Victorian network; it is also used to fit the non-visual label-only prior. \emph{Tail-train} is a rarity-enriched draw that greedily targets per-class quotas of 100 examples weighted by inverse-square-root global frequency, subject to per-urban-centre and per-LGA caps. It increases rare-class support without forcing uniform balance, supplying at least 100 examples for 155 classes compared with 119 in Natural-train (sampling arithmetic in Appendix~\ref{app:harmonisation}). Both training sets share 1{,}424 segments and 64 of 65 training LGAs.

\begin{table*}[!t]
\centering
\caption{Victorian image sets used in the study.}
\label{tab:corpus}
\small
\trcfit{\begin{tabular}{lrrrrrp{78mm}}
\toprule
Set & Images & LGAs & Classes & $\geq$30 & $\geq$100 & Role \\
\midrule
Natural-train & 4{,}493 & 65 & 208 & 165 & 119 & Training draw preserving the network's code frequencies, which also fits the label-only prior \\
Tail-train & 4{,}492 & 64 & 210 & 190 & 155 & Training draw enriched for rare classes, used to test the effect of sampling \\
Holdout-natural & 1{,}746 & 7 & 197 & 121 & 88 & Test set reflecting the source mix, for distribution and class-coverage analyses \\
Holdout-tail & 937 & 4 & 192 & 116 & 71 & Test set enriched for rare classes, for recall on them and never-emitted classes \\
Holdout-region & 900 & 4 & 178 & 89 & 67 & Primary geographical test set in withheld LGAs, for the main, objective and matched-benchmark comparisons \\
\bottomrule
\end{tabular}}
\end{table*}

Three Victorian holdout sets are strictly disjoint by LGA from both training corpora and from one another; together with the external ThaiRAP set (Section~\ref{sec:union}), they form four evaluation sets. \emph{Holdout-natural} preserves the network distribution. \emph{Holdout-tail} oversamples rare classes to measure recall on infrequent codes, so its aggregate averages cannot be compared directly with Holdout-natural; requiring at least 30 training examples in each training corpus and 20 in Holdout-tail leaves 133 of 210 classes reportable. \emph{Holdout-region} withholds the Bendigo Statistical Area Level~4 (SA4) and the adjoining Macedon Ranges LGA, providing 900 segments across four LGAs and 55 road groups.

\begin{figure*}[p]
\centering
\includegraphics[width=\textwidth]{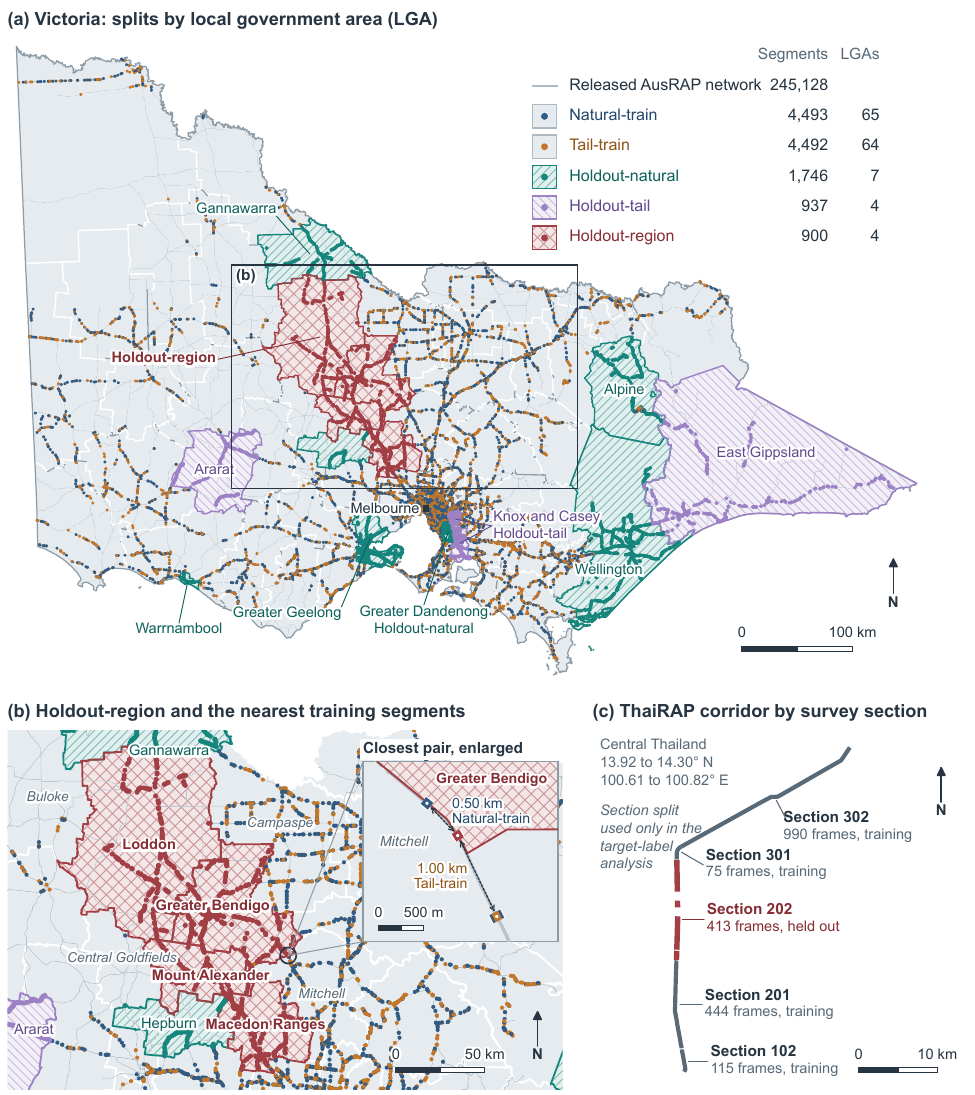}
\caption{Geographical support and split membership. Panel (a) shows Victoria by local government area, with each analysed segment coloured by set. Panel (b) shows the Holdout-region segment closest to both training corpora, and panel (c) shows the ThaiRAP corridor in central Thailand.}
\label{fig:coverage_maps}
\end{figure*}

Administrative LGA boundaries do not guarantee large physical distances where roads cross a border. Minimum geodesic training-to-test separations are 29 to 238\,m for Holdout-natural and Holdout-tail, compared with 496\,m (from Natural-train) and 999\,m (from Tail-train) for Holdout-region (further audit details in Appendix~\ref{app:harmonisation}). Holdout-region therefore carries all primary within-country generalisation claims, while the other two holdouts support distribution and class-coverage checks. Figure~\ref{fig:coverage_maps} maps the geographical distribution of all Victorian splits alongside the external ThaiRAP corridor.

\subsection{Union corpus, evaluation manifest and the ThaiRAP corridor}
\label{sec:union}

The multi-view study trains on the \emph{union corpus}, formed by deduplicating Natural-train and Tail-train into 7{,}561 unique imaged segments with up to three perspective views (forward, left and right). A fixed road-group-disjoint validation fold withholds 630 segments (60 road groups), leaving 6{,}931 segments for training. Before any model is executed, a shared evaluation manifest pins each segment's exact panorama position and available perspective crops so that no segment is dropped and every VLM and CNN decodes identical rows.

For external cross-country testing, we use the 2{,}037 iRAP-coded survey frames collected along one road corridor in central Thailand (\emph{the ThaiRAP corridor}, or \emph{the corridor} for short), publicly released with V-RoAst~\citep{vroast} under its original terms and scored against the released human labels. All ThaiRAP frames are forward-only (no left or right side views). Consecutive frames share identical labels in groups of up to four, representing 519 unique survey points. Across the 36 scored Victorian attributes, the ThaiRAP corridor realises 102 classes; six attributes are constant along the corridor (centreline rumble strips, lane width, grade, roadworks, driver-side sidewalk provision and facilities for bicycles), so ThaiRAP accuracy, macro-F$_1$ and the Weighted Score cover the 30 varying attributes (96 classes). Coverage figures state explicitly whether they use the 102-class universe (all 36 scored attributes) or the 96-class universe (the 30 varying attributes). On ThaiRAP, precision and recall cover all 36 scored attributes, whereas accuracy and macro-F$_1$ cover the 30 that vary.

Moving from Victoria to Thailand simultaneously shifts country, camera capture system and national coding programme, making ThaiRAP a composite domain-shift stress test along a single road. Both jurisdictions use left-hand traffic, but exact coding-manual version numbers behind the two label releases are not documented. Label shift between the two datasets is substantial: the Victorian training majority agrees with the Thai corridor majority on 16 of the 30 varying attributes and differs on 14, and it is incorrect on 47.8\% of scored Thai cells compared with 22.1\% of scored Holdout-region cells. On raw $S_{\mathrm{DW}}$, the Victorian label-only prior scores 0.8522 on Holdout-region and 0.6625 on ThaiRAP.

\subsection{Model checkpoints, training configurations and study controls}
\label{sec:implementation}

We evaluate three compact, open-weights VLM checkpoints capable of local fine-tuning and inference on a single NVIDIA L40S virtual GPU configured with 24\,GB memory: Qwen3.5~0.8B~\citep{qwen35_2026}, Qwen3-VL~2B (the 2B-Instruct checkpoint)~\citep{qwen3vl_report2025}, and Gemma~4~E2B (the E2B-IT checkpoint)~\citep{gemma4_report2026}, referred to hereafter as \emph{the 0.8B}, \emph{the 2B} and \emph{Gemma}. We compare them against three multi-head CNN architectures: ResNet-50~\citep{resnet}, VGG-16~\citep{vgg2015}, and ConvNeXt-Tiny~\citep{convnext2022} (\emph{ConvNeXt} below). Table~\ref{tab:recipes} summarises every fine-tuning recipe and reference baseline evaluated in the study.

\begin{table*}[!t]
\centering
\caption{Summary of VLM fine-tuning recipes and reference baseline configurations.}
\label{tab:recipes}
\scriptsize\setlength{\tabcolsep}{2.6pt}
\trcfit{\begin{tabular}{@{}>{\raggedright\arraybackslash}p{29mm}>{\raggedright\arraybackslash}p{21mm}>{\raggedright\arraybackslash}p{15mm}>{\raggedright\arraybackslash}p{28mm}>{\raggedright\arraybackslash}p{17mm}>{\raggedright\arraybackslash}p{23mm}>{\raggedright\arraybackslash}p{16mm}@{}}
\toprule
Configuration & Training set & Views & Trainable scope & Frame size & Loss / objective & Seeds \\
\midrule
\multicolumn{7}{@{}l}{\emph{Vision-language models (Qwen3.5~0.8B, Qwen3-VL~2B, Gemma~4~E2B)}} \\
Zero-shot (base) & None & Forward & None (frozen) & $640\times480$ & N/A & Deterministic \\
Original recipe & Natural-train (4{,}493) & Forward & Lang.\ attn/MLP, QLoRA $r{=}16$, $\alpha{=}16$ & $512\times384$ (train); $640\times480$ (eval) & Full-sequence CE (prompt included) & 3407, 42, 1234 \\
Prompt-masked control & Natural-train (4{,}493) & Forward & Same as original & Same as original & Completion-only CE & 3407, 42, 1234 \\
Class-weighted objective & Natural-train (4{,}493) & Forward & Same as original & Same as original & Capped inv.-freq.\ slot CE ($\rho{=}0.25$) & 3407, 42, 1234 \\
Tuned recipe (fwd / 3-view) & Union corpus (6{,}931 + 630 val) & Forward or 3 views$^{a}$ & Lang., vision \& projector, rsLoRA $r{=}64$, $\alpha{=}16$ & $640\times480$ (native) & Completion-only CE; view dropout 0.25 & 3407, 42, 1234$^{b}$ \\
Dual readout (linear heads) & Natural-train (4{,}493) & Forward & 36 linear heads on frozen original adapter & $640\times480$ & Plain or logit-adjusted CE & 3407 \\
\midrule
\multicolumn{7}{@{}l}{\emph{Reference baselines}} \\
Label-only prior & Natural-train (labels) & None & Majority code per attribute & N/A & Frequency mode & Deterministic \\
Single-view CNNs (ResNet-50, VGG-16) & Natural-train (4{,}493) & Forward & Full backbone + per-attribute heads$^{c}$ & $224\times224$ & Plain CE (+ plain \& weighted refits) & 3407 (+3-seed refits) \\
Matched CNNs (ResNet-50, VGG-16, ConvNeXt-Tiny) & Union corpus (6{,}931 + 630 val) & Forward or 3 views & Full backbone + per-attribute heads & Tuned on val fold & Plain CE (lr \& resolution grid) & 3407, 42, 1234 \\
\bottomrule
\end{tabular}}
\par\smallskip
\begin{minipage}{\linewidth}\footnotesize
CE denotes cross-entropy; attn, attention; MLP, multilayer perceptron; lr, learning rate; val, validation. $^{a}$One adapter per backbone serves both forward-only and three-view inference via view dropout (1{,}711 of 6{,}931 training rows rendered forward-only). $^{b}$The forward-only Qwen3.5~0.8B arm has two usable seeds (1234 and 2024; seed 3407 was inert on the 40-row probe) and therefore no paired $t(2)$ check. $^{c}$Single-view VGG-16 configuration reconstructed from model registry; saved original outputs omit macro recall.
\end{minipage}
\end{table*}

Under the \emph{original recipe} (single-view), each VLM trains for two epochs with effective batch size four, learning rate $2\times10^{-4}$, 4-bit QLoRA ($r=16$, $\alpha=16$) on language-side attention and MLP projections, and a frozen vision encoder. The data collator retains the roughly 1{,}000-token code enumeration inside the loss and downscales training frames to $512\times384$, whereas evaluation runs at $640\times480$. In the objective study, only the loss changes: the \emph{prompt-masked control} removes prompt tokens from the loss, and the \emph{class-weighted objective} applies capped inverse-frequency slot weights ($\rho=0.25$, weights from 0.741 to a cap of 10; Appendix~\ref{app:objective}). The prompt-masked control shares exact seed and fold with the class-weighted arm so their difference isolates class weighting, whereas comparing either arm against the original recipe also changes the fold at seed 3407 on every backbone and across all three seeds on the 0.8B.

Under the \emph{tuned recipe} (multi-view), each VLM trains on the 6{,}931-segment union training set using rsLoRA at $r=64$ and $\alpha=16$ ($\alpha/\sqrt{r}=2$) across language, vision-tower and projector modules, prompt masking and native $640\times480$ crops (trainable parameter counts and sequence-length fixes in Appendix~\ref{app:mvrecipe}). Stochastic view dropout of 0.25 renders 1{,}711 of the 6{,}931 training examples forward-only so one adapter serves both its \emph{three-view arm} and its \emph{forward-only arm}. The forward-only arm provides the strict control for any claim about side views, because the tuned recipe differs from the original recipe in data volume, resolution, loss masking and rank as well as camera views.

For supervised references, the \emph{single-view CNNs} trained on Natural-train comprise a plain ResNet-50 ($224\times224$ forward crop, one linear head per attribute) and a VGG-16 whose configuration was reconstructed from the model registry and whose saved single-run outputs omit macro recall. Both were also refitted across seeds 3407, 42 and 1234 under a fixed recipe with plain cross-entropy and with the exact class-weighted slot weights of Appendix~\ref{app:objective} to test whether class weighting affects CNNs similarly to VLMs (Appendix~\ref{app:cnn}). For the multi-view benchmark, ResNet-50, VGG-16 and ConvNeXt-Tiny were retrained on the union corpus using the exact same validation fold and evaluation manifest in both view settings, with input resolution and learning rate searched per configuration on the 630-segment validation fold (Appendix~\ref{app:cnn}). These six arms form the \emph{matched CNNs}. Throughout this paper, \emph{single-view} denotes models trained on Natural-train or Tail-train, whereas \emph{forward-only} denotes one-view arms trained on the union corpus; any table or sentence comparing across corpora flags the difference explicitly.

Batch size is held fixed within each compared family and recorded beside every decode time in Section~\ref{sec:cost} (timings are single runs on the L40S vGPU, and VLM-to-CNN speed ratios compare models at their recorded batch sizes). The strict fixed-denominator rule alters the main arms' scores by at most 0.001. The grammar-constrained decoding probe runs strictly at batch size one on a 200-segment subset of Holdout-region for base and fine-tuned Gemma (Appendix~\ref{app:decoding}). The dual readout fits 36 linear heads (plain or logit-adjusted) on the last-prompt-token hidden state of each backbone's seed-3407 original-recipe adapter.

Bootstrap resampling uses 55 road groups on Holdout-region, 60 road groups on the validation fold, and on ThaiRAP either 519 survey points or contiguous chainage blocks. Because adjacent ThaiRAP survey points share 94.6\% of attribute labels and per-point differences of every principal ThaiRAP accuracy contrast exhibit lag-one autocorrelation of 0.31 to 0.69 (median 0.49), principal ThaiRAP contrasts and single-view transfer comparisons are re-estimated using contiguous 1\,km chainage blocks within survey sections (56 blocks; the \emph{1\,km block} interval), paired with a 2\,km sensitivity check (29 blocks). The matched benchmark, the transfer comparison, the precision and recall contrasts and the 1\,km block intervals use 5{,}000 draws, and the other contrasts 2{,}000. For the single-view transfer comparison against ResNet-50 and VGG-16, the \emph{seed-mean interval} sets each VLM's three-seed mean against the single seed-3407 CNN run (resampling test clusters alone), while the \emph{seed-random interval} compares against the three plain CNN refits with both seed sets resampled, paired with Welch's $t$. Matched-benchmark leads in Table~\ref{tab:leads} are read from their four intervals without Holm adjustment; attribute-level base comparisons adjust across 36 attributes, and measurement-type comparisons in Table~\ref{tab:groups} adjust across the six groups within each VLM, CNN, view setting and check.

Two methodological disclosures qualify statistical interpretation. First, regarding model selection, the tuned VLM recipe components (adapter rank, rank stabilisation, prompt masking and vision-tower fine-tuning) and the class-weighted objective's operating point ($\rho=0.25$, chosen on 0.8B seed 3407 and applied unchanged to 2B and Gemma) were selected using Holdout-region results, whereas the matched CNNs' resolution and learning-rate settings, as well as the checkpoint within each tuned VLM run, were selected on the 630-segment validation fold. Second, the seed-random, $t(2)$, Welch and 1\,km block checks, the class-weighted CNN refits, the transfer comparison with single-view CNNs, $S^{*}$, the measurement-type breakdown, the prior-agreement split and the linear heads were added after initial benchmark results had been inspected.

\section{Results and discussion}
\label{sec:results}

\subsection{Fine-tuning and the matched benchmark}
\label{sec:primary}
\label{sec:multiview}

\begin{table*}[!t]
\centering
\caption{Fine-tuning and the matched benchmark on the 900 Holdout-region segments.}
\label{tab:primary}
\small
\begin{tabular*}{\linewidth}{@{\extracolsep{\fill}}lrrr@{\hspace{0.9em}}}
\toprule
Predictor & Accuracy & Macro-F$_1$ & $S^{*}$ \\
\midrule
\multicolumn{4}{@{}l}{\makebox[0pt][l]{\emph{Before the tuned recipe, forward view (fine-tuned rows trained on Natural-train)}}} \\
Label-only prior & 0.7787 & 0.4260 & 0.0000 \\
Qwen3.5 0.8B, zero-shot & 0.4178 & 0.2728 & $-2.2579$ \\
Qwen3-VL 2B, zero-shot & 0.4286 & 0.2647 & $-2.1965$ \\
Gemma~4 E2B, zero-shot & 0.3702 & 0.2701 & $-2.7240$ \\
Qwen3.5 0.8B, original recipe & 0.8458 & 0.6436 & 0.3320 \\
Qwen3-VL 2B, original recipe & 0.8427 & 0.6452 & 0.3066 \\
Gemma~4 E2B, original recipe & 0.8474 & 0.6557 & 0.3270 \\
\midrule
\multicolumn{4}{@{}l}{\makebox[0pt][l]{\emph{Matched benchmark, forward only, with tuned VLMs and CNNs trained on the union corpus}}} \\
Qwen3.5 0.8B, tuned recipe & 0.8710 & 0.7032 & 0.4468 \\
Qwen3-VL 2B, tuned recipe & 0.8757\rlap{$^{\ast}$} & 0.7255 & 0.4726\rlap{$^{\ast}$} \\
Gemma~4 E2B, tuned recipe & \textbf{0.8771}\rlap{$^{\ast}$} & \textbf{0.7297}\rlap{$^{\ast}$} & \textbf{0.4800}\rlap{$^{\ast}$} \\
ResNet-50 & 0.8587 & 0.6904 & 0.3967 \\
VGG-16 & 0.8600 & 0.7171 & 0.4073 \\
ConvNeXt-Tiny & 0.8657 & 0.7149 & 0.4336 \\
\midrule
\multicolumn{4}{@{}l}{\makebox[0pt][l]{\emph{Matched benchmark, three views, with tuned VLMs and CNNs trained on the union corpus}}} \\
Qwen3.5 0.8B, tuned recipe & 0.8728 & 0.7114 & 0.4575 \\
Qwen3-VL 2B, tuned recipe & \textbf{0.8809}\rlap{$^{\ast}$} & \textbf{0.7431} & \textbf{0.5012}\rlap{$^{\ast}$} \\
Gemma~4 E2B, tuned recipe & 0.8785\rlap{$^{\ast}$} & 0.7304 & 0.4920\rlap{$^{\ast}$} \\
ResNet-50 & 0.8607 & 0.7044 & 0.4078 \\
VGG-16 & 0.8574 & 0.7007 & 0.3905 \\
ConvNeXt-Tiny & 0.8697 & 0.7215 & 0.4539 \\
\bottomrule
\end{tabular*}
\par\smallskip
\begin{minipage}{\linewidth}\footnotesize
$^{\ast}$The value leads all three matched CNNs in its panel at every check. Bold marks the best value in each matched panel.
\end{minipage}
\end{table*}

Fine-tuning takes the three VLMs from far below the label-only prior to above it (Table~\ref{tab:primary}, first panel). Zero-shot, they score 0.370 to 0.429 accuracy on Holdout-region under the fixed denominator, against 0.779 for the prior, and their $S^{*}$ of $-2.196$ to $-2.724$ means that their Weighted Score falls short of the prior's by more than twice the prior's own shortfall from a perfect score. With the original single-view recipe the fine-tuned models average 0.8458 (0.8B), 0.8427 (2B) and 0.8474 (Gemma) over seeds 3407, 42 and 1234, and their $S^{*}$ of 0.307 to 0.332 means that they close about a third of the prior's shortfall. At seed 3407 the accuracy lift over the prior is 0.063 to 0.068, and every road-clustered 95\% interval excludes zero. Against each model's own base model, attribute by attribute, 1{,}092 of 1{,}296 road-clustered tests improve and four regress after Holm adjustment within 36 separate families of 36 tests.

Output format does not explain the zero-shot deficit. On a 200-segment probe of Holdout-region, grammar-constrained decoding of base Gemma~4 E2B raises record validity from 0.070 to 1.000 while answered-field accuracy moves only from 0.378 to 0.391, and on the fine-tuned Gemma it leaves accuracy where it was (0.7500 constrained against 0.7496 free) at about 8.8 times the decode time, 46.296 against 5.278\,s per segment at batch 1 and batch 8 (Appendix~\ref{app:decoding}). The prior is fitted on training labels alone and needs no test image, so it is available at deployment. Its 0.779 is high because one value dominates many attributes, so a plausible record and a valid format cannot stand in for a same-row baseline.

\begin{figure*}[!tp]
\centering
\includegraphics[width=\linewidth]{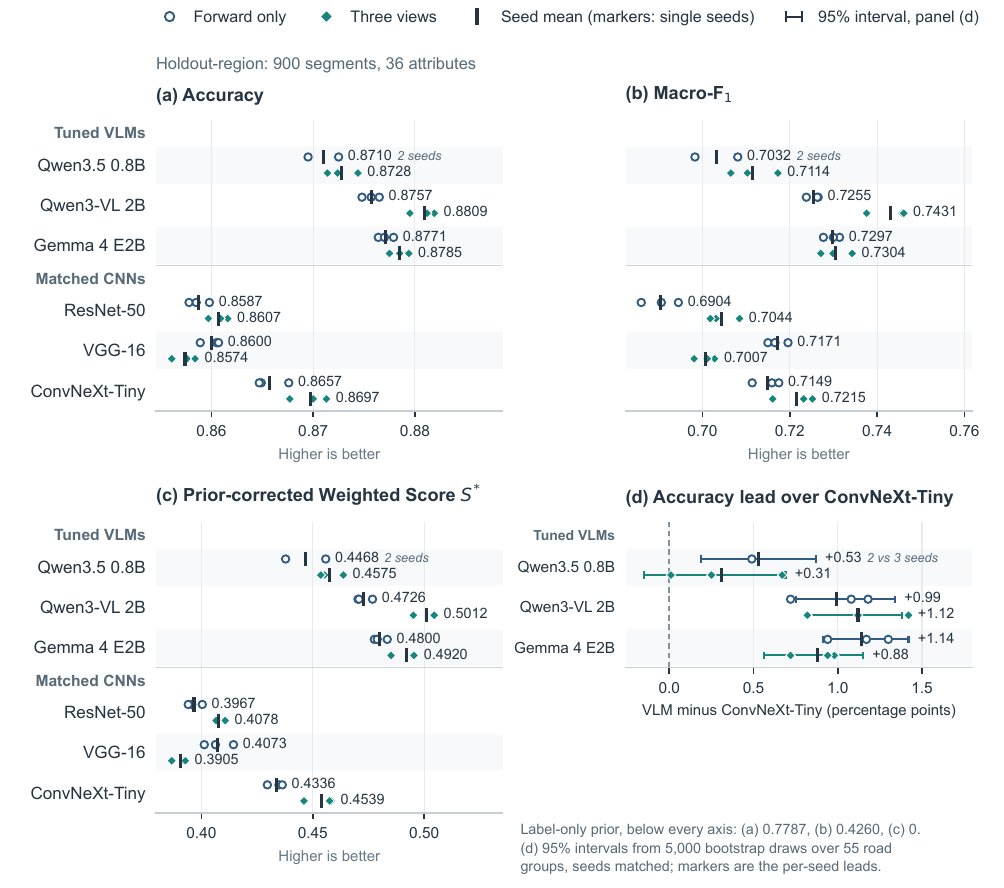}
\caption{The matched benchmark on Holdout-region, showing (a) accuracy, (b) macro-F$_1$, (c) the prior-corrected Weighted Score $S^{*}$ and (d) each VLM's accuracy lead over the matched ConvNeXt-Tiny.}
\label{fig:multiview}
\end{figure*}

The lower panels of Table~\ref{tab:primary} are the matched benchmark, which sets the tuned VLM recipe (Sections~\ref{sec:models} and~\ref{sec:implementation}) against ResNet-50, VGG-16 and ConvNeXt-Tiny trained on the same union corpus with the same views, over seeds 3407, 42 and 1234. Figure~\ref{fig:multiview} plots every seed, Table~\ref{tab:groups} splits the means by measurement type and Table~\ref{tab:leads} gives each accuracy lead with its interval.

On Holdout-region, the tuned Qwen3-VL 2B and Gemma~4 E2B are more accurate than every CNN backbone trained on the same corpus with the same views, in both view settings, and all four checks of Section~\ref{sec:inference} exclude zero in each of the twelve contrasts (Table~\ref{tab:leads}, panel a). Over ConvNeXt-Tiny, the closest CNN in every row, the 2B leads by $+0.0099$ $[+0.0075, +0.0134]$ with the forward view and $+0.0112$ $[+0.0082, +0.0138]$ with three, and Gemma by $+0.0114$ $[+0.0091, +0.0142]$ and $+0.0088$ $[+0.0056, +0.0115]$ (seed-matched intervals over road groups). The leads over ResNet-50 and VGG-16 are larger, at $+0.0157$ to $+0.0235$. For the three-view 2B against ConvNeXt the per-seed leads are $+0.0082$, $+0.0142$ and $+0.0112$ at seeds 3407, 42 and 1234 (Figure~\ref{fig:multiview}d).

The smaller 0.8B is more accurate than ResNet-50 in both settings ($+0.0123$ and $+0.0120$) and than VGG-16 with three views ($+0.0154$), at every check. Against ConvNeXt it leads by $+0.0053$ $[+0.0019, +0.0087]$ with the forward view and by $+0.0031$ $[-0.0015, +0.0069]$ with three, and its forward-only leads over VGG-16 ($+0.0110$) and ConvNeXt hold at the two resampling checks.

On macro-F$_1$, eight of the 18 VLM-against-CNN contrasts are leads at every check. They are the forward-only Gemma over all three backbones (over ConvNeXt by $+0.0148$ $[+0.0069, +0.0189]$), the forward-only 2B over ResNet-50, and both models with three views over ResNet-50 and VGG-16. The three-view 2B's $+0.0216$ $[+0.0062, +0.0317]$ over ConvNeXt holds at every check but the paired $t(2)$. On $S^{*}$, 14 of the 18 contrasts are leads at every check. Twelve are the 2B's and Gemma's, which close 0.47 to 0.50 of the prior's shortfall against 0.39 to 0.45 for the CNNs ($+0.038$ to $+0.047$ over ConvNeXt), and two are the three-view 0.8B's over ResNet-50 and VGG-16.

The lead also appears on the validation fold, which tuned the CNN settings and selected the VLM checkpoints. On its 630 segments from 60 road groups, the seed-3407 three-view 2B leads three-view ConvNeXt by $+0.0088$ $[+0.0022, +0.0155]$ and the forward-only 2B leads forward-only ConvNeXt by $+0.0069$ $[-0.0012, +0.0145]$ (conditional).

With the recipe fixed, three views add $+0.0052$ $[+0.0022, +0.0078]$ on the 2B (seed-random) and $+0.0013$ $[-0.0010, +0.0037]$ on Gemma. The tuned three-view recipe gains $+0.0270$ to $+0.0381$ over each backbone's original recipe (seed-random, Holm $p$ 0.003), most of it from the recipe and the larger corpus.

\begin{table*}[!t]
\centering
\caption{The matched benchmark by measurement type, as seed-mean accuracy on Holdout-region within the six groups.}
\label{tab:groups}
\small
\begin{tabular*}{\linewidth}{@{\extracolsep{\fill}}lrrrrrr@{\hspace{0.9em}}}
\toprule
Predictor & Binary (9) & Spatial (7) & Count (2) & Regulatory (3) & Qualitative (6) & Named (9) \\
\midrule
Label-only prior & 0.8640 & 0.6430 & 0.7483 & 0.5959 & 0.9219 & 0.7711 \\
\midrule
\multicolumn{7}{@{}l}{\emph{Forward only}} \\
Qwen3.5 0.8B & 0.9458 & 0.7745 & 0.8586 & 0.7763 & 0.9305 & 0.8659 \\
Qwen3-VL 2B & 0.9454 & 0.7779 & \textbf{0.8665} & \textbf{0.7835}\rlap{$^{\dagger}$} & 0.9328 & \textbf{0.8767}\rlap{$^{\ast}$} \\
Gemma~4 E2B & \textbf{0.9493} & \textbf{0.7849} & 0.8635 & 0.7780\rlap{$^{\dagger}$} & \textbf{0.9346} & 0.8743\rlap{$^{\ast}$} \\
ResNet-50 & 0.9349 & 0.7647 & 0.8506 & 0.7370 & 0.9319 & 0.8491 \\
VGG-16 & 0.9377 & 0.7669 & 0.8502 & 0.7338 & 0.9270 & 0.8542 \\
ConvNeXt-Tiny & 0.9440 & 0.7716 & 0.8535 & 0.7496 & 0.9302 & 0.8591 \\
\midrule
\multicolumn{7}{@{}l}{\emph{Three views}} \\
Qwen3.5 0.8B & 0.9458 & 0.7703 & 0.8650 & 0.7816 & 0.9291 & 0.8740 \\
Qwen3-VL 2B & 0.9501 & \textbf{0.7851}\rlap{$^{\dagger}$} & \textbf{0.8793}\rlap{$^{\ast}$} & \textbf{0.7891}\rlap{$^{\ast}$} & \textbf{0.9349} & \textbf{0.8811}\rlap{$^{\ast}$} \\
Gemma~4 E2B & \textbf{0.9502} & 0.7813 & 0.8746 & 0.7786 & 0.9319 & 0.8808\rlap{$^{\ast}$} \\
ResNet-50 & 0.9347 & 0.7648 & 0.8502 & 0.7422 & 0.9309 & 0.8564 \\
VGG-16 & 0.9309 & 0.7587 & 0.8506 & 0.7421 & 0.9277 & 0.8536 \\
ConvNeXt-Tiny & 0.9460 & 0.7736 & 0.8607 & 0.7568 & 0.9303 & 0.8673 \\
\bottomrule
\end{tabular*}
\par\smallskip
\begin{minipage}{\linewidth}\footnotesize
$^{\ast}$The lead over the matched ConvNeXt-Tiny holds at every check, after Holm adjustment over the six groups. $^{\dagger}$The lead holds at the two resampling checks. Bold marks the best value in each panel.
\end{minipage}
\end{table*}

\begin{table*}[!t]
\centering
\caption{Accuracy leads of the tuned VLMs over the matched CNNs, with 95\% intervals.}
\label{tab:leads}
\small\setlength{\tabcolsep}{5pt}
\trcfit{\begin{tabular}{@{}lllll@{}}
\toprule
 & & \multicolumn{3}{c}{VLM minus CNN, accuracy difference and 95\% interval} \\
\cmidrule(l){3-5}
Tuned VLM & Views & ResNet-50 & VGG-16 & ConvNeXt-Tiny \\
\midrule
\multicolumn{5}{@{}l}{\emph{(a) Holdout-region, 900 segments, with intervals over 55 road groups}} \\
Qwen3.5 0.8B & forward only & $+0.0123$ $[+0.0087, +0.0176]^{\ast}$ & $+0.0110$ $[+0.0061, +0.0159]^{\dagger}$ & $+0.0053$ $[+0.0019, +0.0087]^{\dagger}$ \\
Qwen3-VL 2B & forward only & $+0.0170$ $[+0.0126, +0.0233]^{\ast}$ & $+0.0157$ $[+0.0120, +0.0206]^{\ast}$ & $+0.0099$ $[+0.0075, +0.0134]^{\ast}$ \\
Gemma~4 E2B & forward only & $+0.0184$ $[+0.0143, +0.0245]^{\ast}$ & $+0.0171$ $[+0.0134, +0.0213]^{\ast}$ & $+0.0114$ $[+0.0091, +0.0142]^{\ast}$ \\
\addlinespace
Qwen3.5 0.8B & three views & $+0.0120$ $[+0.0083, +0.0165]^{\ast}$ & $+0.0154$ $[+0.0120, +0.0192]^{\ast}$ & $+0.0031$ $[-0.0015, +0.0069]$ \\
Qwen3-VL 2B & three views & $+0.0201$ $[+0.0159, +0.0263]^{\ast}$ & $+0.0235$ $[+0.0199, +0.0286]^{\ast}$ & $+0.0112$ $[+0.0082, +0.0138]^{\ast}$ \\
Gemma~4 E2B & three views & $+0.0177$ $[+0.0133, +0.0239]^{\ast}$ & $+0.0211$ $[+0.0173, +0.0264]^{\ast}$ & $+0.0088$ $[+0.0056, +0.0115]^{\ast}$ \\
\midrule
\multicolumn{5}{@{}l}{\emph{(b) ThaiRAP, 2{,}037 frames, with intervals over 56 contiguous 1\,km blocks}} \\
Qwen3.5 0.8B & forward only & $+0.0046$ $[-0.0037, +0.0126]$ & $-0.0211$ $[-0.0312, -0.0110]^{\ddagger}$ & $-0.0089$ $[-0.0162, -0.0015]^{\ddagger}$ \\
Qwen3-VL 2B & forward only & $+0.0547$ $[+0.0462, +0.0631]^{\ast}$ & $+0.0291$ $[+0.0186, +0.0395]^{\dagger}$ & $+0.0412$ $[+0.0336, +0.0487]^{\dagger}$ \\
Gemma~4 E2B & forward only & $+0.0610$ $[+0.0529, +0.0698]^{\ast}$ & $+0.0354$ $[+0.0261, +0.0448]^{\dagger}$ & $+0.0475$ $[+0.0392, +0.0558]^{\ast}$ \\
\addlinespace
Qwen3.5 0.8B & three views & $-0.0058$ $[-0.0133, +0.0017]$ & $+0.0290$ $[+0.0193, +0.0390]^{\dagger}$ & $+0.0011$ $[-0.0053, +0.0077]$ \\
Qwen3-VL 2B & three views & $+0.0280$ $[+0.0208, +0.0355]^{\dagger}$ & $+0.0629$ $[+0.0537, +0.0727]^{\ast}$ & $+0.0349$ $[+0.0286, +0.0412]^{\dagger}$ \\
Gemma~4 E2B & three views & $+0.0314$ $[+0.0222, +0.0408]^{\dagger}$ & $+0.0662$ $[+0.0552, +0.0780]^{\ast}$ & $+0.0382$ $[+0.0293, +0.0472]^{\dagger}$ \\
\bottomrule
\end{tabular}}
\par\smallskip
\begin{minipage}{\linewidth}\footnotesize
$^{\ast}$The lead holds at every check. $^{\dagger}$The lead holds at the two resampling checks. $^{\ddagger}$The CNN is more accurate, and the deficit holds on the seed-matched mean only. In a cell without a mark the interval includes zero.
\end{minipage}
\end{table*}

Table~\ref{tab:groups} splits the matched benchmark by the measurement types of Table~\ref{tab:measurement_groups}. A VLM has the highest seed-mean accuracy in every group and both view settings. The advantage is largest on the three speed-limit attributes of the regulatory group, where the 2B and Gemma lead the matched CNNs by $+0.022$ to $+0.050$, and on the nine named-category attributes ($+0.0135$ to $+0.0276$). Qualitative grade is saturated. After Holm adjustment over the six groups within each VLM, CNN and view setting, named category is the one group whose lead over ConvNeXt holds at every check for both models in both view settings.

\subsection{External transfer to a ThaiRAP corridor}
\label{sec:transfer}

\begin{figure*}[!tp]
\centering
\includegraphics[width=\linewidth]{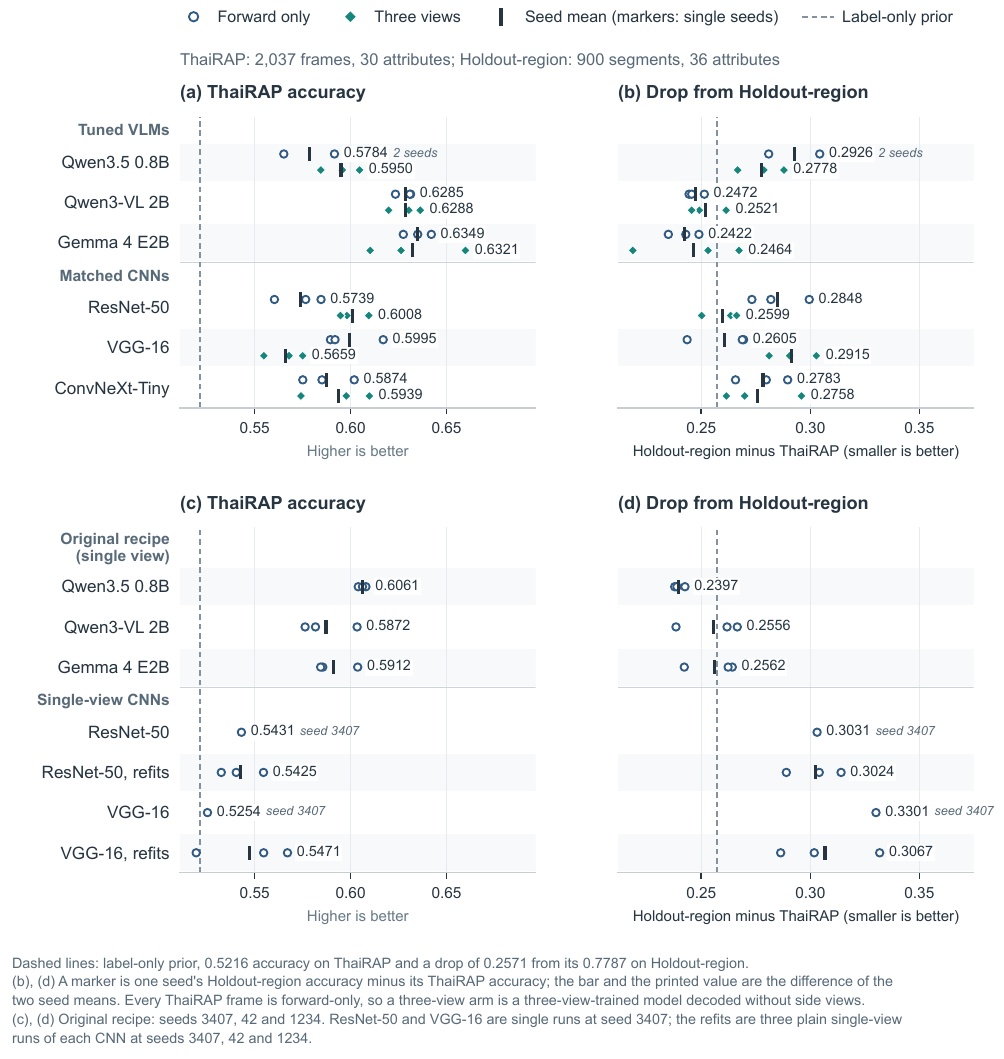}
\caption{Transfer to the ThaiRAP corridor with every training seed, showing accuracy on ThaiRAP and the drop from Holdout-region for the matched-benchmark arms (a, b) and for the single-view models (c, d).}
\label{fig:transfer}
\end{figure*}

\begin{table*}[!t]
\centering
\caption{Transfer from Holdout-region to the ThaiRAP corridor.}
\label{tab:transfer}
\small
\renewcommand{\arraystretch}{0.97}
\begin{tabular*}{\linewidth}{@{\extracolsep{\fill}}lrrrrr@{}}
\toprule
 & \multicolumn{2}{c}{Accuracy} & & \multicolumn{2}{c}{ThaiRAP} \\
\cmidrule(lr){2-3}\cmidrule(lr){5-6}
Predictor & Holdout-region & ThaiRAP & Drop & $S_{\mathrm{DW}}$ & $S^{*}$ \\
\midrule
\multicolumn{6}{@{}l}{\emph{Image-independent reference}} \\
Label-only prior & 0.7787 & 0.5216 & 0.257 & 0.6625 & 0.0000 \\
\midrule
\multicolumn{6}{@{}l}{\emph{Single view, trained on the 4{,}493 Natural-train segments}} \\
Qwen3.5 0.8B, original recipe & 0.8458 & \textbf{0.6061} & \textbf{0.240} & \textbf{0.7472} & \textbf{0.2509} \\
Qwen3-VL 2B, original recipe & 0.8427 & 0.5872 & 0.256 & 0.7461 & 0.2475 \\
Gemma~4 E2B, original recipe & 0.8474 & 0.5912 & 0.256 & 0.7435 & 0.2399 \\
ResNet-50 & 0.8450 & 0.5425 & 0.302 & 0.7023 & 0.1177 \\
VGG-16 & \textbf{0.8538} & 0.5471 & 0.307 & 0.7027 & 0.1192 \\
\midrule
\multicolumn{6}{@{}l}{\emph{Matched benchmark, forward only, trained on the 7{,}561-segment union corpus}} \\
Qwen3.5 0.8B, tuned recipe & 0.8710 & 0.5784 & 0.293 & 0.7319 & 0.2055 \\
Qwen3-VL 2B, tuned recipe & 0.8757 & 0.6285 & 0.247 & 0.7751 & 0.3337 \\
Gemma~4 E2B, tuned recipe & \textbf{0.8771} & \textbf{0.6349} & \textbf{0.242} & \textbf{0.7757} & \textbf{0.3354} \\
ResNet-50 & 0.8587 & 0.5739 & 0.285 & 0.7268 & 0.1905 \\
VGG-16 & 0.8600 & 0.5995 & 0.261 & 0.7449 & 0.2440 \\
ConvNeXt-Tiny & 0.8657 & 0.5874 & 0.278 & 0.7374 & 0.2218 \\
\midrule
\multicolumn{6}{@{}l}{\emph{Matched benchmark, three views, trained on the 7{,}561-segment union corpus}} \\
Qwen3.5 0.8B, tuned recipe & 0.8728 & 0.5950 & 0.278 & 0.7425 & 0.2369 \\
Qwen3-VL 2B, tuned recipe & \textbf{0.8809} & 0.6288 & 0.252 & \textbf{0.7769} & \textbf{0.3390} \\
Gemma~4 E2B, tuned recipe & 0.8785 & \textbf{0.6321} & \textbf{0.246} & 0.7724 & 0.3255 \\
ResNet-50 & 0.8607 & 0.6008 & 0.260 & 0.7475 & 0.2518 \\
VGG-16 & 0.8574 & 0.5659 & 0.291 & 0.7152 & 0.1561 \\
ConvNeXt-Tiny & 0.8697 & 0.5939 & 0.276 & 0.7473 & 0.2512 \\
\bottomrule
\end{tabular*}
\par\smallskip
\begin{minipage}{\linewidth}\footnotesize
Bold marks the best value within each block, and a smaller drop is better.
\end{minipage}
\end{table*}

ThaiRAP is one road of 519 survey points, coded under another programme and captured with another camera, so the results in this section describe that corridor. On Holdout-region the original-recipe VLMs are level with the single-view ResNet-50 on accuracy and 0.006 to 0.011 below the single-view VGG-16 (Table~\ref{tab:transfer}).

Every learned model loses accuracy on the corridor (Table~\ref{tab:transfer} and Figure~\ref{fig:transfer}). Over three seeds the original-recipe VLMs fall from 0.8458 to 0.6061 (0.8B), 0.8427 to 0.5872 (2B) and 0.8474 to 0.5912 (Gemma), a drop of 0.24 to 0.26. ResNet-50 and VGG-16, trained on the same 4{,}493 Natural-train images, fall from 0.8461 to 0.5431 and from 0.8555 to 0.5254, and their three plain refits average 0.5425 and 0.5471 on ThaiRAP, drops of about 0.30 to 0.33. The VLMs therefore lose less accuracy than either CNN. On the seed-mean interval, which sets the VLM seed means against the seed-3407 CNN runs, the drop is smaller by 0.047 to 0.063 than ResNet-50's and by 0.074 to 0.090 than VGG-16's, and against the refits (seed-random) by 0.046 to 0.063 and 0.051 to 0.067. The difference in drop excludes zero in all 408 intervals of this analysis (accuracy and macro-F$_1$, every check and resampling unit, and a second attribute set that rescores Holdout-region on the 30 shared attributes). Welch's $t$ on the seed values also excludes zero throughout.

The VLMs are also more accurate than both CNNs on ThaiRAP. Against ResNet-50's seed-3407 run they lead by $+0.044$ to $+0.063$ (seed-mean interval) at every check and resampling unit, on accuracy and macro-F$_1$, and against its three refits by $+0.045$ to $+0.064$ (seed-random), with Welch's $t$ excluding zero for every VLM. Against VGG-16 they lead the seed-3407 run (0.5254) by $+0.062$ to $+0.081$ (seed-mean interval) and its three refits (0.5471 on average) by $+0.040$ to $+0.059$ (seed-random), and both leads exclude zero with every resampling unit. Against the refits, Welch's $t$ on the seeds alone includes zero.

On ThaiRAP the VLMs stay 0.066 to 0.084 above the label-only prior's 0.5216 at every check and resampling unit. ResNet-50's seed-3407 run is 0.021 above the prior, with an interval that excludes zero at every resampling unit. VGG-16's seed-3407 run is level with the prior on accuracy, at $+0.0038$ $[-0.0018, +0.0091]$ with survey points, and its refits average $+0.0255$ with an interval that includes zero once seeds are resampled. On macro-F$_1$ both CNNs score above the prior ($+0.034$ to $+0.044$). On $S^{*}$, which puts the two test sets on one scale, the original-recipe VLMs close about a quarter of the prior's shortfall on the corridor (0.240 to 0.251), and the single-view CNNs, including their plain and class-weighted refits, close 0.074 to 0.126, all above zero, so VGG-16's closeness to the prior holds for accuracy only. Fine-tuning is what lifts the VLMs above the prior on ThaiRAP, because their zero-shot $S^{*}$ there is $-0.49$ to $-0.82$.

More training data closes the gap to the original recipe. The six CNN arms trained on the 7{,}561-segment union corpus average 0.566 to 0.601 on the corridor, level with the original-recipe VLMs (Table~\ref{tab:transfer}). The tuned recipe, trained on that corpus, scores 0.6288 (2B) and 0.6321 (Gemma) with three views, above the original recipe by $+0.0417$ $[+0.0277, +0.0546]$ and $+0.0409$ $[+0.0255, +0.0554]$ (seed-random, Holm $p$ 0.003 each), gains that also exclude zero under $t(2)$ and with 1\,km blocks.

In the matched benchmark, where VLMs and CNNs share the union corpus and the view setting, the tuned 2B and Gemma lead every CNN backbone on ThaiRAP accuracy in both settings, by $+0.028$ to $+0.066$ on the seed-matched means (Table~\ref{tab:leads}, panel b, and Figure~\ref{fig:transfer}a). All twelve leads hold at the two resampling checks with 1\,km blocks, and five hold at every check, the forward-only Gemma over ConvNeXt ($+0.0475$) among them. Table~\ref{tab:leads} marks the checks that each of the other seven passes. On $S^{*}$ the three-view 2B's lead over ConvNeXt ($+0.088$) holds at every check and Gemma's ($+0.074$) at the two resampling checks. On macro-F$_1$, ten of the twelve leads hold at every check.

The tuned 0.8B leads three-view VGG-16 on ThaiRAP ($+0.0290$) and is within 0.022 of the other matched CNNs (Table~\ref{tab:leads}, panel b).

Among the objective variants of Section~\ref{sec:interventions}, one gain on ThaiRAP holds at every check applied to it. Gemma's class-weighted objective adds $+0.0116$ $[+0.0070, +0.0158]$ accuracy over its original recipe (seed-random, Holm $p$ 0.006 in the objective family) and excludes zero under $t(2)$ $[+0.0031, +0.0201]$ and with 1\,km $[+0.0044, +0.0182]$ and 2\,km $[+0.0022, +0.0191]$ blocks. That comparison changes prompt masking as well as the weights (Section~\ref{sec:implementation}). On the 2B the objective's accuracy gain is $+0.0230$ on the seed-random interval, and on the 0.8B accuracy falls ($-0.0315$).

\label{sec:replication}The checks above allow for two sources of dependence on the corridor. Training seeds move results on ThaiRAP more than on Holdout-region. Over 22 arms with at least two usable seeds, the median seed standard deviation of accuracy is 0.0109 on ThaiRAP against 0.0012 on Holdout-region, about nine times as large, which is why every transfer claim here rests on three seeds and a seed-only check. Adjacent survey points also share 94.6\% of their attribute labels. With contiguous 1\,km chainage blocks in place of survey points, 85 of the 91 principal ThaiRAP contrasts whose survey-point interval excludes zero still exclude it, and 83 with 2\,km blocks, and no verdict changes sign.

\subsection{Label shift and a direction convention as sources of transfer loss}
\label{sec:transfer-sources}

\begin{table}[!t]
\centering
\caption{ThaiRAP accuracy decomposed by prior agreement.}
\label{tab:thaiprior}
\small\setlength{\tabcolsep}{3.0pt}
\trcfit{\begin{tabular}{lrrrr}
\toprule
Predictor & Acc. & Prior-wrong & Agree 16 & Differ 14 \\
\midrule
Label-only prior & 0.522 & n/a & 0.927 & 0.058 \\
Qwen3-VL 2B, original recipe & 0.587 & 0.187 & \textbf{0.850} & 0.286 \\
Qwen3-VL 2B, three views & 0.629 & \textbf{0.276} & 0.822 & 0.408 \\
Gemma~4 E2B, three views & 0.632 & 0.257 & 0.818 & 0.419 \\
Gemma~4 E2B, forward only & \textbf{0.635} & 0.268 & 0.815 & \textbf{0.429} \\
ResNet-50, three views & 0.601 & 0.217 & 0.808 & 0.364 \\
VGG-16, three views & 0.566 & 0.242 & 0.746 & 0.360 \\
ConvNeXt-Tiny, three views & 0.594 & 0.238 & 0.799 & 0.359 \\
\bottomrule
\end{tabular}}
\par\smallskip
\begin{minipage}{\linewidth}\footnotesize
Bold marks the best model mean in each column.
\end{minipage}
\end{table}

Much of the loss on ThaiRAP sits where the Victorian majority code no longer holds (Table~\ref{tab:thaiprior}). The Victorian training majority is also the Thai majority on 16 of the 30 varying attributes and differs on the other 14. Every learned model trades part of the prior's accuracy on agreeing attributes for gains on differing ones. On the 2B, accuracy on prior-wrong cells rises from 0.187 for the original recipe to 0.236 for single-view rsLoRA at rank 64, 0.259 for the class-weighted objective and 0.276 for three views (three-seed means). The original recipe keeps the most of the prior's accuracy and gains the least on prior-wrong cells, consistent with greater reliance on the carried Victorian majority behind its drop of 0.24 to 0.26.

Intervals on the prior-agreement split show where the tuned 2B and Gemma lead the matched CNNs in the same view setting. On the 14 differing attributes they lead all three CNNs in all twelve comparisons, by $+0.026$ to $+0.102$ (seed-matched means). Eleven hold with both seed sets resampled and four at every check, namely the forward-only 2B and Gemma over ResNet-50 and over ConvNeXt.

One direction-convention attribute adds seed noise on ThaiRAP in every model family. For carriageway the Victorian training majority is code 3, undivided, whereas 2{,}033 of the 2{,}037 ThaiRAP frames carry code 1, one direction of a divided road. The prior scores 0.0020 there, and a run's carriageway accuracy on ThaiRAP is close to the share of frames on which it answers code 1, a per-seed default that ranges from 0.0309 to 0.9956 across 65 ThaiRAP runs. Carriageway accounts for a median 29\% of the ThaiRAP seed variance of accuracy. The effect does not appear on Holdout-region because 718 of its 900 segments are undivided.

\subsection{Precision, recall, class coverage and decode time}
\label{sec:coverage}
\label{sec:interventions}
\label{sec:readout}
\label{sec:cost}

\begin{figure*}[!t]
\centering
\includegraphics[width=\linewidth]{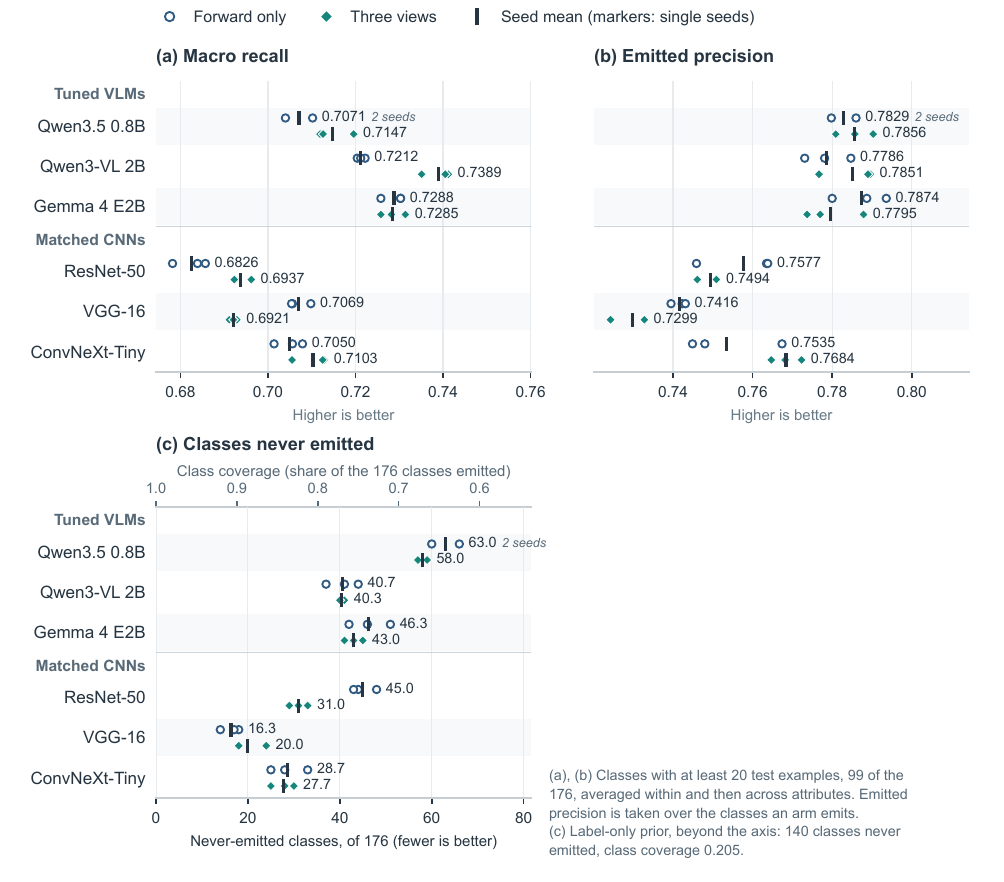}
\caption{Recall, precision and class coverage of the matched-benchmark arms on Holdout-region, showing (a) macro recall and (b) emitted precision on the 99 classes with at least 20 test examples, and (c) supported classes never emitted, of 176.}
\label{fig:coveragecost}
\end{figure*}

Table~\ref{tab:codelevel} gives precision, recall and two coverage counts for the twelve arms of the matched benchmark on Holdout-region, and Figure~\ref{fig:coveragecost} shows every seed. On macro recall over the 99 classes with at least 20 test examples, the tuned Qwen3-VL 2B and Gemma~4 E2B lead every CNN backbone in both view settings by $+0.0143$ to $+0.0468$, and all twelve leads hold at every check of Section~\ref{sec:inference}. Over ConvNeXt-Tiny the leads run from $+0.0163$ (forward-only 2B) to $+0.0286$ $[+0.0168, +0.0384]$ (three-view 2B, seed-matched interval over road groups). The 0.8B recalls more than ResNet-50 in both settings ($+0.0245$ and $+0.0211$) and than VGG-16 with three views ($+0.0226$), at every check.

\begin{table*}[!t]
\centering
\caption{Precision, recall and class coverage of the matched-benchmark arms on the 900 Holdout-region segments.}
\label{tab:codelevel}
\small
\begin{tabular*}{\linewidth}{@{\extracolsep{\fill}}lrrrrrr@{\hspace{0.9em}}}
\toprule
 & Macro & Macro & Emitted & Tail & Ever-correct & Never \\
Predictor & precision & recall & precision & recall & coverage & emitted \\
\midrule
\multicolumn{7}{@{}l}{\emph{Forward only}} \\
Qwen3.5 0.8B, tuned recipe & 0.7312 & 0.7071 & 0.7829 & 0.0422 & 0.602 & 63.0 \\
Qwen3-VL 2B, tuned recipe & \textbf{0.7659} & 0.7212\rlap{$^{\ast}$} & 0.7786 & 0.0573 & 0.665 & 40.7 \\
Gemma~4 E2B, tuned recipe & 0.7511 & \textbf{0.7288}\rlap{$^{\ast}$} & \textbf{0.7874} & 0.0628 & 0.653 & 46.3 \\
ResNet-50 & 0.7208 & 0.6826 & 0.7577 & 0.0823 & 0.627 & 45.0 \\
VGG-16 & 0.7416 & 0.7069 & 0.7416 & \textbf{0.1089} & \textbf{0.739} & \textbf{16.3} \\
ConvNeXt-Tiny & 0.7490 & 0.7050 & 0.7535 & 0.0565 & 0.659 & 28.7 \\
\midrule
\multicolumn{7}{@{}l}{\emph{Three views}} \\
Qwen3.5 0.8B, tuned recipe & 0.7371 & 0.7147 & \textbf{0.7856} & 0.0639 & 0.621 & 58.0 \\
Qwen3-VL 2B, tuned recipe & \textbf{0.7795} & \textbf{0.7389}\rlap{$^{\ast}$} & 0.7851 & 0.0628 & 0.693 & 40.3 \\
Gemma~4 E2B, tuned recipe & 0.7570 & 0.7285\rlap{$^{\ast}$} & 0.7795 & \textbf{0.0675} & 0.638 & 43.0 \\
ResNet-50 & 0.7404 & 0.6937 & 0.7494 & 0.0563 & 0.695 & 31.0 \\
VGG-16 & 0.7299 & 0.6921 & 0.7299 & 0.0592 & \textbf{0.705} & \textbf{20.0} \\
ConvNeXt-Tiny & 0.7595 & 0.7103 & 0.7684 & 0.0657 & 0.695 & 27.7 \\
\bottomrule
\end{tabular*}
\par\smallskip
\begin{minipage}{\linewidth}\footnotesize
$^{\ast}$The value leads all three matched CNNs in its panel at every check. Bold marks the best value in each panel, which is the lowest for the never-emitted count.
\end{minipage}
\end{table*}

On precision over the same 99 classes, the 2B and Gemma lead ResNet-50 in both view settings and VGG-16 with three views on macro precision at every check ($+0.0165$ to $+0.0496$), and do not differ from ConvNeXt at the resampling checks. On emitted precision the six VLM arms score 0.779 to 0.787 against 0.730 to 0.768 for the CNNs. Seven of the 2B's and Gemma's twelve leads hold at every check and three more at the two resampling checks, and the 0.8B leads at every check in five of its six contrasts.

The CNNs emit more distinct classes, with lower precision on the classes they emit. VGG-16 and ConvNeXt-Tiny never emit 16.3 to 28.7 of the 176 supported classes, against 40.3 to 63.0 for the tuned VLMs (Figure~\ref{fig:coveragecost}c), 74 to 80 for the original recipe, 107 to 122 for the base VLMs and 140 for the prior.

Tail recall, on the 77 Holdout-region classes with fewer than 20 test examples, is 0.042 to 0.109 across the twelve arms, VLMs and CNNs alike. On ThaiRAP, where precision and recall cover all 36 scored attributes (Section~\ref{sec:union}), macro-recall leads hold at every check in five of the 2B's six contrasts and two of Gemma's.

Omission follows training support. Of the 176 classes, 36 have fewer than 50 examples in all 4{,}493 Natural-train segments, the original-recipe runs never emit 35 or 36 of them, and they hold only 130 of the 32{,}400 Holdout-region labels.

Two mitigations raise the fine-tuned VLMs' coverage (Table~\ref{tab:levers}). The class-weighted objective cuts the never-emitted classes of the original recipe from 75.7 to 60.3 on the 2B and from 74.7 to 52.7 on Gemma (three-seed means), and raises macro-F$_1$ by $+0.0365$, $+0.0280$ and $+0.0299$ on the 2B, Gemma and the 0.8B at the two resampling checks and under $t(2)$ at no measurable cost in accuracy. A linear readout, 36 linear heads on each backbone's seed-3407 original-recipe adapter, emits 0.852 to 0.898 of the classes at 0.12 to 0.14\,s per segment, at a cost of 0.005 to 0.028 of Holdout-region accuracy. On ThaiRAP the generated record stays 0.062 to 0.177 more accurate than the heads.

\begin{table*}[!t]
\centering
\caption{Class coverage, accuracy and cost on common Holdout-region axes.}
\label{tab:levers}
\footnotesize
\trcfit{\begin{tabular}{llrrrrrrrr}
\toprule
Backbone & Recipe or readout & Accuracy & Macro-F$_1$ & Never & Ever-correct & Tail recall & Train (min) & s/segment (batch) & GPU-h, network \\
\midrule
Qwen3.5 0.8B & original recipe & 0.8458 & 0.6436 & 78.0 & 0.521 & 0.0218 & 59 & 2.973 (8) & 202 \\
 & class-weighted objective & 0.8456 & 0.6734 & 60.3 & 0.595 & 0.0535 & 107 & 2.918 (8) & 199 \\
 & tuned recipe, forward only & 0.8710 & 0.7032 & 63.0 & 0.602 & 0.0422 & 68 & 4.388 (8) & 299 \\
 & tuned recipe, three views & \textbf{0.8728} & \textbf{0.7114} & 58.0 & 0.621 & 0.0639 & 182 & 13.196 (8) & 899 \\
 & plain heads & 0.8188 & 0.6683 & \textbf{18} & \textbf{0.688} & \textbf{0.0641} & n/a & \textbf{0.1188} (8) & 8.1 \\
\midrule
Qwen3-VL 2B & original recipe & 0.8427 & 0.6452 & 75.7 & 0.530 & 0.0112 & 72 & 6.481 (4) & 441 \\
 & class-weighted objective & 0.8493 & 0.6817 & 60.3 & 0.593 & 0.0443 & 93 & 6.007 (4) & 409 \\
 & tuned recipe, forward only & 0.8757 & 0.7255 & 40.7 & 0.665 & 0.0573 & 168 & 3.215 (8) & 219 \\
 & tuned recipe, three views & \textbf{0.8809} & \textbf{0.7431} & 40.3 & 0.693 & 0.0628 & 237 & 3.251 (8) & 221 \\
 & plain heads & 0.8371 & 0.6941 & \textbf{26} & \textbf{0.705} & \textbf{0.0665} & n/a & \textbf{0.1188} (8) & 8.1 \\
\midrule
Gemma~4 E2B & original recipe & 0.8474 & 0.6557 & 74.7 & 0.549 & 0.0242 & 104 & 5.258 (8) & 358 \\
 & class-weighted objective & 0.8462 & 0.6836 & 52.7 & 0.614 & 0.0556 & 108 & 5.019 (8) & 342 \\
 & tuned recipe, forward only & 0.8771 & 0.7297 & 46.3 & 0.653 & 0.0628 & 237 & 10.088 (4) & 687 \\
 & tuned recipe, three views & \textbf{0.8785} & \textbf{0.7304} & 43.0 & 0.638 & \textbf{0.0675} & 393 & 10.703 (4) & 729 \\
 & plain heads & 0.8288 & 0.6754 & \textbf{24} & \textbf{0.659} & 0.0483 & n/a & \textbf{0.1404} (8) & 9.6 \\
\midrule
Reference & label-only prior & 0.7787 & 0.4260 & 140 & 0.205 & 0.0000 & n/a & n/a & n/a \\
 & ResNet-50, single view & 0.8461 & 0.6651 & 56 & 0.562 & 0.0098 & 1.9 & 0.00114 (64) & 0.08 \\
 & VGG-16, single view & 0.8555 & 0.6887 & 35 & 0.682 & 0.0296 & 4.3 & 0.00161 (64) & 0.11 \\
\midrule
Matched CNN & ResNet-50, forward only & 0.8587 & 0.6904 & 45.0 & 0.627 & 0.0823 & 14.3 & 0.0032 (n/a) & 0.22 \\
 & ResNet-50, three views & 0.8607 & 0.7044 & 31.0 & 0.695 & 0.0563 & 46.1 & 0.0079 (n/a) & 0.54 \\
 & VGG-16, forward only & 0.8600 & 0.7171 & 16.3 & 0.739 & 0.1089 & 31.8 & 0.0058 (n/a) & 0.39 \\
 & VGG-16, three views & 0.8574 & 0.7007 & 20.0 & 0.705 & 0.0592 & 527.1 & 0.0038 (n/a) & 0.26 \\
 & ConvNeXt-Tiny, forward only & 0.8657 & 0.7149 & 28.7 & 0.659 & 0.0565 & 10.8 & 0.00535 (64) & 0.36 \\
 & ConvNeXt-Tiny, three views & 0.8697 & 0.7215 & 27.7 & 0.695 & 0.0657 & 68.6 & 0.0309 (64) & 2.1 \\
\bottomrule
\end{tabular}}
\par\smallskip
\begin{minipage}{\linewidth}\footnotesize
Bold marks the best VLM value within each backbone, which is the lowest for the never-emitted count and the decode time.
\end{minipage}
\end{table*}

The same class weights help a CNN that starts with narrow coverage. Refitted on Natural-train at three seeds under one fixed recipe (Appendix~\ref{app:cnn}), ResNet-50 gains $+0.0156$ $[+0.0097, +0.0185]$ macro-F$_1$ (seed-matched, with $t(2)$ $[+0.0055, +0.0256]$) and about 16 fewer never-emitted classes (58.3 to 42.0), within the VLMs' reductions of 15 to 22, at an accuracy change of $-0.0015$ $[-0.0043, +0.0005]$. VGG-16 gains nothing measurable ($+0.0013$ $[-0.0035, +0.0053]$ macro-F$_1$, never-emitted classes up from 35.7 to 39.0).

Decoding dominates the cost of every VLM configuration (Table~\ref{tab:levers}). The original-recipe adapters decode at 2.973 to 6.481\,s per segment, so coding all 245{,}128 segments of the Victorian export would take about 200 to 440 GPU-hours. The three-view Qwen3-VL 2B needs about 221 hours and the matched three-view ConvNeXt-Tiny about 2, a ratio of about 105 at the recorded batch sizes of 8 and 64. The linear heads above read the same fine-tuned features at 0.12 to 0.14\,s per segment. These totals leave out image retrieval and rendering. What the decode cost buys is the accuracy lead over ConvNeXt on Holdout-region, concentrated on the speed-limit and named-category attributes, and the larger leads on ThaiRAP.

We recommend that evaluations of image-based pre-coders report, beside accuracy, a label-only prior scored on the same rows, which alone would have ruled out the three zero-shot VLMs, and $S^{*}$, a rescaling that states how much of the prior's shortfall a model closes on a scale shared by both test sets. They should use a fixed field denominator that counts missing and invalid fields as wrong, and report precision and recall, with precision also taken over the classes a model emits. They should also report tail recall, the never-emitted count by training-support band, and accuracy on cells where the prior is wrong. A claim that crosses regions needs at least three training seeds and a seed-only check, and a 40-row distinct-record check before a full decode flags adapters that return one record for every input.

The evidence supports pre-coding that an expert verifies before formal use. Review time and correction rates were not measured, and the fine-tuned models are research prototypes without accreditation as sources of attribute data~\citep{airap_accreditation}. A record that looks complete invites acceptance without a check of rare alternatives~\citep{parasuraman1997}, so a deployment would need a tested rule for sending fields to human judgement.

\subsection{Limitations}
\label{sec:limitations}

The geographical evidence rests on one held-out Victorian region of four LGAs and 55 road groups and on one ThaiRAP corridor of 519 survey points, where country, camera and coding programme change together. Imagery retrievability is 88.9\% in major urban areas against 56.1\% in rural areas (Section~\ref{sec:imagery}), so the evaluation covers roads where an image exists.

\section{Conclusion}
\label{sec:conclusion}

Local QLoRA fine-tuning lifts three compact open VLMs from 0.370 to 0.429 zero-shot accuracy to 0.843 to 0.847 on Holdout-region, above the label-only prior's 0.779. With a tuned recipe, Qwen3-VL 2B and Gemma~4 E2B are more accurate there than ResNet-50, VGG-16 and ConvNeXt-Tiny trained on the same union corpus and views (0.876 to 0.881 against 0.857 to 0.870). All twelve leads hold at every check, and the three-view 2B leads ConvNeXt-Tiny by $+0.0112$ $[+0.0082, +0.0138]$. The leads also hold on $S^{*}$, a rescaling of the Weighted Score, and eight of them hold on macro-F$_1$. The smaller Qwen3.5 0.8B is more accurate than ResNet-50, and than VGG-16 with three views. Side views add $+0.0052$ accuracy to the 2B.

On the ThaiRAP corridor, the original-recipe VLMs keep more of their accuracy than the single-view CNNs trained on the same Natural-train images. They fall by 0.24 to 0.26, against about 0.30 to 0.33 for ResNet-50 and VGG-16, and the difference excludes zero at every check. They lead ResNet-50 by 0.044 to 0.063 accuracy at every check, stay 0.066 to 0.084 above the label-only prior where ResNet-50 is 0.021 above it and the seed-3407 VGG-16 level with it, and on $S^{*}$ close about a quarter of the prior's shortfall (0.240 to 0.251) against 0.074 to 0.126 for those CNNs and their plain and class-weighted refits. Against CNNs trained on the same union corpus, the tuned 2B and Gemma lead every backbone by $+0.028$ to $+0.066$ accuracy at the two resampling checks, and five of the twelve leads also hold at the seed-only checks. Gemma's class-weighted recipe adds $+0.0116$ accuracy over its original recipe at every check applied to it. Seed spread on the corridor is about nine times that on Holdout-region, which is why every transfer claim here rests on three seeds, and it stays far below the 0.04 to 0.08 transfer gap over the single-view CNNs.

On Holdout-region the tuned 2B and Gemma also recall more of the 99 of 176 classes with at least 20 test examples than every matched CNN, and the 0.8B more than ResNet-50 and three-view VGG-16. The CNNs decode faster and emit more distinct classes, and a class-weighted objective and linear heads on the same fine-tuned features narrow both gaps (Section~\ref{sec:cost}). The results support trials of locally fine-tuned, expert-reviewed pre-coding evaluated by the protocol of Section~\ref{sec:coverage}. Future work should recode a label sample independently to set the noise ceiling, score the frozen recipes on further regions, and add external roads with paired captures under verified coding specifications.

\section*{Declaration of competing interest}
\noindent The authors declare that they have no known competing financial interests or personal relationships that could have appeared to influence the work reported in this paper.

\section*{Funding}
\noindent This research did not receive any specific grant from funding agencies in the public, commercial, or not-for-profit sectors.

\appendix
\makeatletter
\@addtoreset{table}{section}
\@addtoreset{figure}{section}
\gdef\thesection{\@Alph\c@section}
\def\trc@fmt@section{\appendixname~}
\def\@seccntformat#1{%
  \ifcsname trc@fmt@#1\endcsname\csname trc@fmt@#1\endcsname\fi
  \csname the#1\endcsname\@seccntDot\hskip 0.5em}
\makeatother

\section{Data preparation and training settings}
\label{app:data}

\subsection{Label conventions, leakage checks, sampling and rendering}
\label{app:harmonisation}

Two labelling conventions can be recovered from the export itself. On divided carriageways a sidewalk is coded passenger-side in 35.34\% of segments and driver-side in 0.35\%. Sidewalks are not built in medians, so under left-hand traffic driver-side denotes the median side and passenger-side the outer verge. The prompt states this for the ten side-specific attributes because it cannot be read from pixels, and it holds in both countries.

The export also contains 133 road names suffixed \texttt{\_REVERSE}, covering 14{,}150 segments. Of these, 14{,}140 carry carriageway code 2, none lies within 5\,m of a forward segment, and bearings oppose in 98.1\% of matched pairs, so they are the opposite carriageway. Because splits are assigned by whole LGA, both carriageways within an LGA always share a split (Section~\ref{sec:corpora}). Five Holdout-natural segments lie within 100\,m of a Natural-train segment (nine of a Tail-train one), and Holdout-region, although at least 496\,m from either training corpus, still shares 16 road names with Natural-train and 17 with Tail-train.

Segment midpoints carry ASGS Edition~3~\citep{asgs} and 2021 SEIFA~\citep{seifa} attributes for stratification. Under distribution-preserving sampling a class needs 2.22\% prevalence (100 in 4{,}500) to yield 100 examples. Only 104 classes in the pool are that common, and matching Tail-train's 155 classes with at least 100 examples would take about 20{,}109 segments, about 4.5 times as many. Tail-train therefore adds training support for rare classes without balancing the predictions. Tail-train's greedy quota fill is capped at 25 to 30\% of the draw per urban centre, with a further cap per LGA. The two 4{,}500-segment draws share 1{,}427 segments (the imaged corpora 1{,}424).

Views are rendered from zoom-2 panorama tiles at the road bearing as $640\times480$ crops with a $100^\circ$ field of view and zero pitch. The evaluation manifest takes the complete forward, left and right triplet at the 25\% position of the segment, otherwise the triplet at the 75\% position, otherwise the forward view alone with the absent views recorded. The median panorama offset from the segment midpoint is 4.9\,m (95th percentile 10.3\,m).

\subsection{Objective variants}
\label{app:objective}

Prompt masking removes the code enumeration of about 1{,}000 tokens that the original recipe keeps in the loss for every example. The slot loss locates each value by its digit run and weights it by a capped inverse frequency. The weight is a power of the training frequency, which differs from the effective-number form of class-balanced losses~\citep{cui2019}, and is given by
\[
\tilde w_{a,c}=\min\bigl\{\max\{(\pi_{a,c}+10^{-6})^{-\rho},\,1\},\,10\bigr\},\qquad
w_{a,c}=\tilde w_{a,c}\Big/\textstyle\sum_{c'}\pi_{a,c'}\,\tilde w_{a,c'},
\]
so the frequency-weighted mean weight over an attribute's codes is one, with frequencies from training labels only. At the operating point, $\rho=0.25$ without logit adjustment, the weights run from 0.741 through a median of 1.956 to 9.99991 against the cap of 10. With both corrections off, the slot loss is ordinary cross-entropy and reproduces the prompt-masked control to the digit.

\subsection{Tuned recipe and adapter checks}
\label{app:mvrecipe}

The tuned-recipe adapter is rsLoRA~\citep{rslora2023} at rank 64 and alpha 16, a scale of $\alpha/\sqrt{r}=2$, over language, vision and projector modules. It has 300 targets and 98{,}566{,}144 trainable parameters on the 2B, 359 and 119{,}685{,}120 on Gemma, and 236 and 53{,}383{,}168 on the 0.8B. Two silent failures were fixed before training. The collator's downscaling was removed so that native frames are forced, and a sequence bound of 2{,}048 that could have truncated a three-view answer was raised to 3{,}072. Captions name the side each view shows. View dropout 0.25 renders 1{,}711 of the 6{,}931 training examples forward-only, so one adapter serves both view settings. Record validity and loss curves do not detect an adapter that has stopped reading the image, so every tuned-recipe decode starts with a 40-row probe that counts distinct records, and an inert seed is reported, never replaced. Validation loss selects a checkpoint within a run and never a model, corpus or hyperparameter.

\subsection{CNN references}
\label{app:cnn}

The single-view ResNet-50~\citep{resnet} reads the same rows and 25\% forward view at $224\times224$ with one linear head per attribute (AdamW at $3\times10^{-4}$, weight decay $10^{-4}$, OneCycleLR, batch 64, 15 epochs, unweighted cross-entropy). It omits the balanced cross-entropy, attention pooling and multi-frame input of \citet{kacan2020} and the recall-based loss weighting and sequential enhancement of \citet{kacan2024}. The single-view VGG-16~\citep{vgg2015} configuration is reconstructed, and its macro recall was not retained. The matched CNNs cross ResNet-50, VGG-16 and ConvNeXt-Tiny~\citep{convnext2022} with forward-only and three-view inputs on the union corpus. Input resolution and learning rate were searched per configuration on the validation fold. The class-weighted refits, added after review, retrain ResNet-50 and VGG-16 on Natural-train at seeds 3407, 42 and 1234 with the fixed single-view recipe above, once with plain cross-entropy and once with the class weights of Appendix~\ref{app:objective}. No grid was run, so nothing was selected on a validation fold or a test set, and the plain and class-weighted runs at one seed share their fold.

\subsection{Decoding}
\label{app:decoding}

The prompt enumerates every admissible code because the mapping is not guessable. Under a compact schema with placeholder values, base Gemma returned well-formed JSON with invented codes that never parsed, and nine attributes have non-contiguous code sets, with speed codes on odd values only. Record validity falls roughly as $p^{38}$ when each field is valid with probability $p$. Base Gemma produces complete admissible records on Holdout-region 8.7\% of the time although 92.8\% of its fields are admissible, which is why fields are scored and record validity is reported only as a check.

Section~\ref{sec:decoding} gives the decoding rules and batch sizes, and Section~\ref{sec:primary} the 200-segment grammar probes. The constrained decoder's per-sequence mask forces batch 1. On the fine-tuned Gemma, unconstrained batch-1 decodes take 39.975\,s per segment (the 200-row run's latency probe) and 44.57\,s (a five-segment run) against 5.278\,s at batch 8, so most of the 8.8-fold cost of constrained decoding (46.296\,s per segment) is lost batching, and the grammar itself adds about 4 to 16\% at batch 1.

\bibliographystyle{elsarticle-harv}
\bibliography{references}
\end{document}